%% file: main.tex
\documentclass[10pt,twocolumn,letterpaper]{article}

\PassOptionsToPackage{table}{xcolor}

\usepackage[pagenumbers]{cvpr} 

\input{preamble}

\usepackage{multirow}
\usepackage{float}

\usepackage{booktabs,graphicx,tabularx}
\usepackage{capt-of}

\definecolor{rankfirst}{RGB}{255,179,179}
\definecolor{ranksecond}{RGB}{255,204,153}
\definecolor{rankthird}{RGB}{255,255,153}

\newcommand{\best}[1]{\cellcolor{rankfirst}#1}
\newcommand{\second}[1]{\cellcolor{ranksecond}#1}
\newcommand{\third}[1]{\cellcolor{rankthird}#1}

\usepackage{pifont}

\usepackage{amssymb}
\usepackage{xspace}
\usepackage{svg}
\newcommand{\ours}{OpenVGL\xspace}
\definecolor{cvprblue}{rgb}{0.21,0.49,0.74}
\usepackage{bibunits}
\usepackage[breaklinks,colorlinks,allcolors=cvprblue]{hyperref}

\usepackage{booktabs}
\usepackage{multirow}
\usepackage{pifont}

\def\confName{CVPR}
\def\confYear{2027}

\title{\ours: Multi-view Pre-training Enables Efficient Visual Geometry Learning \vspace{-4mm}}

\author{
Zhongxiao Cong$^{1*}$ \qquad Alan Z. Song$^{2*}$ \qquad Andrew Owens$^{1}$ \qquad Shubham Tulsiani$^{2}$ \\
{\small $^{1}$Cornell University \quad $^{2}$Carnegie Mellon University}\\
{\small \textit{project \& code}: \textcolor{blue}{https://open-vgl.github.io/}}}

\begin{document}
\twocolumn[{%
\renewcommand\twocolumn[1][]{#1}%
\maketitle
\vspace{-14mm}
\begin{center}
    \includegraphics[width=\textwidth]{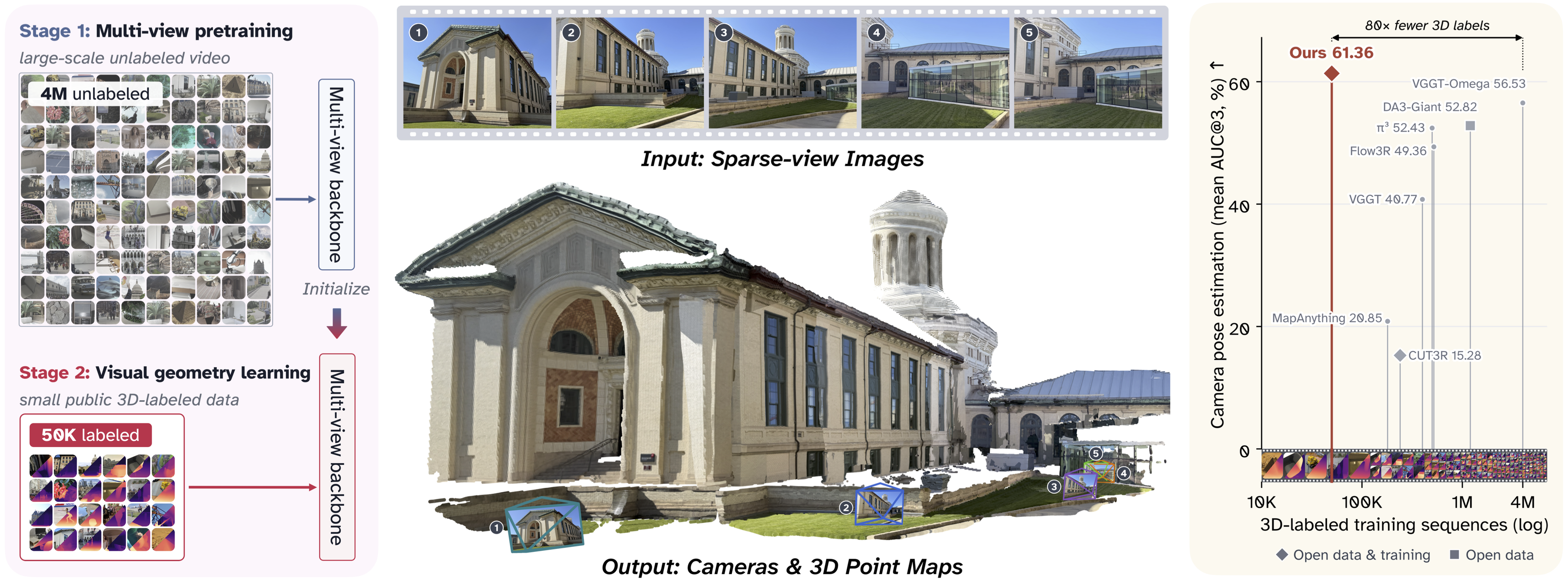}
    \vspace{-6mm}
    \captionof{figure}{
    \textbf{Open and data-efficient visual geometry learning through multi-view pre-training.}
    OpenVGL provides a fully reproducible training pipeline using only public data, \emph{\textbf{pre-training on 4M unlabeled video clips}} and adapting to \emph{\textbf{3D prediction using only 50K  labeled scenes}} (left). With up to 80$\times$ fewer 3D labels than recent methods, it produces accurate in-the-wild 3D reconstructions and achieves state-of-the-art performance for camera pose estimation and geometry prediction.
    }
    \label{fig:teaser}
\end{center}
}]

{\renewcommand{\thefootnote}{*}\footnotetext{Equal contribution.}}

\input{sec/0_abstract}    
\input{sec/1_intro_st}
\input{sec/2_related_work}
\input{sec/3_multi-view_pretraining}

\input{sec/4_3d_training}

\input{sec/5_conclusion}

{
    \small
    \bibliographystyle{ieeenat_fullname}
    \bibliography{main}
}

\input{sec/X_suppl}

\end{document}

%% file: preamble.tex
\newcommand{\todo}[1]{{\color{red}#1}}

%% file: sec/0_abstract.tex
\begin{abstract}
Feed-forward visual geometry models have steadily improved by training on ever-larger 3D-labeled datasets, with recent systems using millions of annotated sequences. However, such data is costly to obtain, and often proprietary, making these systems difficult to reproduce and study. We hypothesize that generalizable visual geometry prediction need not rely on large-scale 3D supervision \ie multi-view representations can be learned from abundant videos without 3D annotations, and then adapted for 3D prediction with a modest amount of labeled data. Specifically, we pre-train a multi-view transformer on millions of clips from existing video datasets using dense correspondence prediction as the sole objective, and find that the learned features match or outperform those from other pre-training objectives across several downstream tasks \eg scene flow and robot action prediction. We then adapt this backbone using only 50K publicly available 3D-labeled sequences, and the resulting model, \ours, \textbf{matches or outperforms state-of-the-art models trained on millions of 3D-labeled sequences}. \ours thus provides a fully open and efficient recipe for visual geometry learning, which we hope allows the community to better study and improve these models.
\vspace{-0.5cm}

\end{abstract}

%% file: sec/1_intro_st.tex
\section{Introduction}
\label{sec:intro}

Recent years have seen a growing interest in feed-forward visual geometry models that, given a set of images or a video, can directly infer the corresponding camera poses and 3D geometry~\cite{wang2023DUSt3R,wang2025vggt,wang2025pi,depthanything3}. The predominant approach for improving these models has been to scale up multi-view data with 3D labels, and recent systems~\cite{wang2025vggt,depthanything3,wang2026vggtomega} now leverage millions of annotated scenes. In this work, we explore an alternative, inspired by the training recipe for language models~\cite{devlin2019bert,brown2020language}, where curated task-specific data (\eg for instruction following) is comparatively small in scale, and its efficacy builds upon pre-training with vast amounts of generic, uncurated text. Analogously, we hypothesize that generalizable visual geometry prediction need not rely on \emph{large-scale 3D supervision} --- that pre-training on unlabeled videos can yield multi-view representations that can then be efficiently adapted for 3D prediction using only a modest amount of labeled data.

Such a decoupling of multi-view pre-training and 3D training can be beneficial in two ways. First, it allows leveraging readily available videos, including from domains where 3D labels are scarce (\eg egocentric interactions or dynamic scenes in the wild), and the resulting multi-view features can directly improve downstream 3D prediction. Second, it makes the 3D training stage efficient, and small enough to be both reproducible and analyzable. Current leading systems increasingly rely on proprietary or unreleased data, and at their scale, even basic design choices (\eg the coordinate frame for predictions, or the training objective) are prohibitively expensive to study. In contrast, a small 3D training stage using only public data allows for a reproducible pipeline, where such choices can be investigated systematically by the scientific community.

To instantiate this paradigm, we present \ours, a fully open pipeline for visual geometry learning that comprises multi-view pre-training followed by 3D training. For pre-training, we build on the factored correspondence prediction objective from prior work~\cite{cong2026flow3r} \ie predicting dense correspondences between two frames using the patchwise features of the source and the global camera token of the target, which encourages the backbone to encode geometry and camera motion rather than merely match appearance. While this objective was previously used as an auxiliary loss alongside 3D supervision, we instead adopt it as the \emph{\textbf{sole pre-training objective}}, using pseudo-labels from an open-data 2D matching model~\cite{zhang2025ufm}. We pre-train a multi-view transformer (initialized from DINOv2~\cite{oquab2023dinov2}) with this objective on about 4M clips from existing video datasets, spanning static and dynamic scenes, egocentric interactions, and robot manipulation, and then adapt it for 3D prediction via camera and geometry supervision on only 50K publicly available labeled sequences.

We find that multi-view pre-training alone yields useful representations. Across a range of downstream tasks (camera and geometry prediction, 2D correspondence, scene flow, and robot action prediction), our pre-trained features match or outperform those obtained via alternative objectives \eg image, video, or multi-view self-supervision~\cite{oquab2023dinov2,bardes2024vjepa,zhao2026erayzer}, and despite not being trained with 3D supervision, perform comparably to (and in some cases better than) those from 3D-supervised visual geometry models. We also find that these representations can be efficiently adapted for 3D prediction \ie \ours matches or outperforms state-of-the-art visual geometry models that are trained on millions of 3D-labeled sequences (see Fig.~\ref{fig:teaser}). More broadly, we believe that multi-view pre-training on videos offers a complementary way to scale visual geometry models beyond what 3D-labeled data alone allows, and that this paradigm can help the community better study and improve them.

%% file: sec/2_related_work.tex
\section{Related Work}
\label{sec:formatting}

\vspace{1.5mm}
\noindent \textbf{Feed-forward visual geometry models.}
Building on the pairwise pointmap regression of DUSt3R~\cite{wang2023DUSt3R}, feed-forward models have been extended to dynamic scenes~\cite{zhang2024monst3r}, streaming input~\cite{cut3r}, and many views~\cite{wang2025vggt,wang2025pi,depthanything3,wang2026vggtomega}.
Over the years, these models have identified effective choices of architecture, initialization, and training objectives.
VGGT~\cite{wang2025vggt} established alternating frame-wise and global attention for multi-view reasoning, $\pi^3$~\cite{wang2025pi} removed the dependence on a fixed reference view, and Depth Anything 3~\cite{depthanything3} showed that a pre-trained DINOv2~\cite{oquab2023dinov2} with minimal modifications suffices as a multi-view model.
Our framework builds on these insights while focusing on an orthogonal aspect: a multi-view pre-training stage that shifts most of the learning to unlabeled video, allowing the 3D stage to use only 50K public sequences and remain fully reproducible while producing state-of-the-art results.

\vspace{1.5mm}
\noindent \textbf{Dense correspondence.}
Estimating 2D correspondence between images has also seen remarkable progress, from optical flow between consecutive frames~\cite{teed2020raft,wang2024searaft} to point tracking through entire videos~\cite{karaev2024cotracker3,harley2025alltracker,zholus2025tapnext}. 
Our framework leverages models for dense matching across wide baselines~\cite{edstedt2024roma,edstedt2025romav2,zhang2025ufm} as these are trained using small-scale 3D data ($5-10k$ scenes) and can reliably infer correspondences between arbitrary image pairs. 
While these models are designed to match features between images and thus learn visually discriminative rather than geometry-aware representations, we find that their accurate correspondence outputs on in-the-wild video make them excellent teachers for multi-view learning via large-scale pre-training.

\vspace{1.5mm}
\noindent \textbf{Multi-view representation learning.}
We are inspired by the success of image~\cite{he2022masked,oquab2023dinov2,simeoni2025dinov3} and video~\cite{bardes2024vjepa} representation learning methods that have shown the benefits of rich features for numerous downstream visual understanding tasks. While several works have explored pre-training mechanisms for learning multi-view representations via cross-view completion~\cite{weinzaepfel2022croco,croco_v2} or novel-view synthesis~\cite{jiang2025rayzer,zhao2026erayzer,prestel2026rayderscalableselfsupervisednovel}, their promise has not yet transferred to learning state-of-the-art visual geometry models.
We instead build on Flow3r~\cite{cong2026flow3r}, which improved a (closed-data) state-of-the-art model using correspondence alongside large-scale 3D labels as finetuning supervision.
We instead use correspondence prediction as the sole \emph{pre-training objective} on large-scale unlabeled video, before open-data 3D training.
To our knowledge, we are the first to truly scale such pre-training and show that it outperforms state-of-the-art visual geometry models even with much less 3D data.

%% file: sec/3_multi-view_pretraining.tex
\providecommand{\todo}[1]{\textcolor{red}{[TODO: #1]}}

\begin{figure*}[t]
  \centering
  \includegraphics[width=\linewidth]{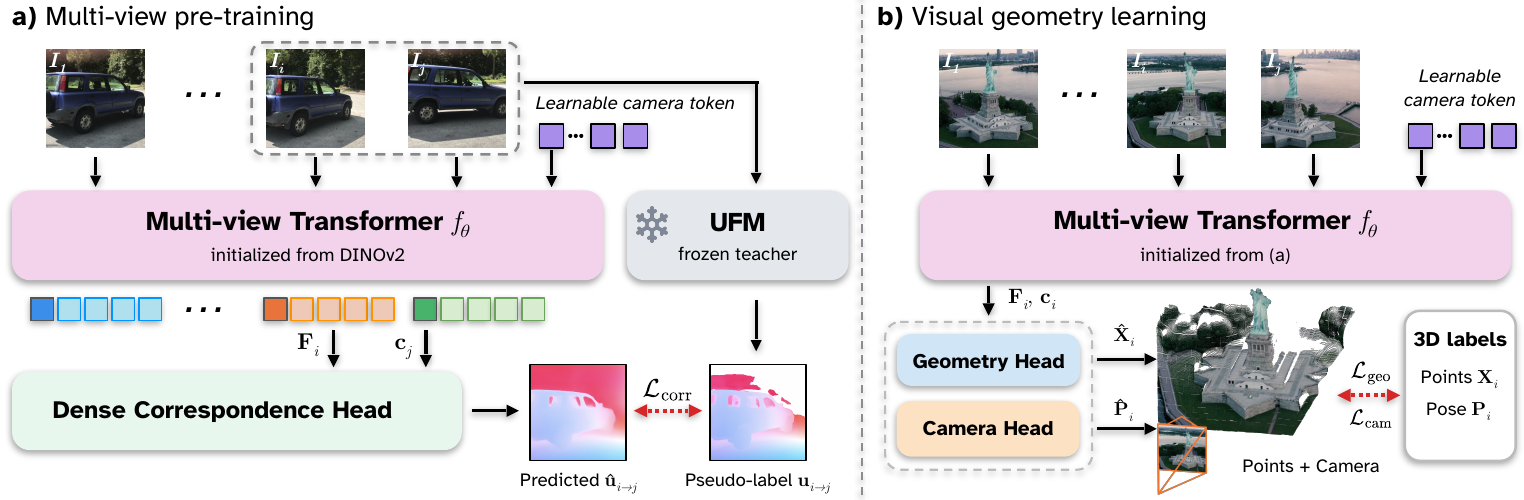}
    \caption{\textbf{Method overview.} \ours consists of two stages.
    (a)~We pre-train a multi-view transformer $f_\theta$, initialized from DINOv2~\cite{oquab2023dinov2}, on unlabeled data. A dense correspondence head takes the patch tokens $\mathbf{F}_i$ of frame $i$ and the camera token $\mathbf{c}_j$ of frame $j$, and predicts the location of each pixel of frame $i$ in frame $j$. We supervise this prediction with pseudo-labels from a frozen UFM~\cite{zhang2025ufm}.
    (b)~We discard the correspondence head and train $f_\theta$ with geometry and camera heads on 50K public labeled sequences.}
  \label{fig:arch}
\vspace{-0.3cm}
\end{figure*}

\section{Multi-view Pre-training}
\label{sec:pretrain}

Our goal is to enable multi-view pre-training that can leverage large-scale unlabeled data  for learning rich multi-view features.
Our approach builds on the insight of Flow3r~\cite{cong2026flow3r} that `factored' dense correspondence prediction serves as an informative task for visual geometry learning, and our framework adopts this as the sole pre-training objective, with pseudo-labels from an off-the-shelf correspondence model~\cite{zhang2025ufm}.
We describe the pre-training setup in Sec.~\ref{sec:pretrain_setup}, then validate the choice of supervision and the effect of data scale in Sec.~\ref{sec:pretrain_ablation}, and finally scale up pre-training and analyze the learned representations in Sec.~\ref{sec:feature_analysis}.

\subsection{Setup}
\label{sec:pretrain_setup}

\paragraph{Architecture.}
Given $N$ frames $\{\mathbf{I}_i\}_{i=1}^{N}$ of a video, a multi-view transformer $f_\theta$ produces per-frame patch tokens $\mathbf{F}_i \in \mathbb{R}^{N_p \times D}$ and a camera token $\mathbf{c}_i \in \mathbb{R}^{D}$.
Following Depth Anything 3~\cite{depthanything3}, we instantiate $f_\theta$ using a pre-trained DINOv2 ViT~\cite{oquab2023dinov2}.
Its first layers attend within each frame, and the remaining layers alternate between within-frame and cross-frame attention.
We use a single learnable camera token shared across all frames, from which $\mathbf{c}_i$ is obtained.

\begin{table*}[t]

\caption{\textbf{Comparison of pre-trained representations} on four downstream tasks, each evaluated by training a task-specific head.
\colorbox{rankfirst}{Best}, \colorbox{ranksecond}{second-best}, and \colorbox{rankthird}{third-best} results are highlighted among methods without 3D supervision; 3D-supervised models are shown for reference.
Our model consistently achieves the best performance across all evaluated tasks among methods without 3D supervision.}

\vspace{-0.2cm}
\label{tab:feature_all}
\centering
\footnotesize
\def\edgepad{1pt}
\def\namegap{3pt}
\def\fixgap{12pt}
\def\best#1{\cellcolor{rankfirst}#1}%
\def\second#1{\cellcolor{ranksecond}#1}%
\def\third#1{\cellcolor{rankthird}#1}%
\newcommand{\featuretab}{%
\begin{tabular}{@{\hspace{\edgepad}}l@{\hspace{\namegap}}c@{\hspace{\fixgap}}>{\columncolor{white}[0.5\fixgap][\tabcolsep]}c*{8}{c}>{\columncolor{white}[\tabcolsep][\edgepad]}c@{\hspace{\edgepad}}}
\toprule
& & \multicolumn{3}{c}{\textbf{Camera \& Geometry}}
  & \multicolumn{3}{c}{\textbf{2D Flow}}
  & \multicolumn{2}{c}{\textbf{3D Scene Flow}}
  & \multicolumn{2}{c}{\textbf{Action}} \\
& & \multicolumn{3}{c}{\textit{Matterport3D}}
  & \multicolumn{3}{c}{\textit{StaticThings3D}}
  & \multicolumn{2}{c}{\textit{PointOdyssey}}
  & \multicolumn{2}{c}{\textit{RoboCasa365}} \\
\cmidrule(lr){3-5}\cmidrule(lr){6-8}\cmidrule(lr){9-10}\cmidrule(lr){11-12}
Method & 3D supervision?
& AUC@15$\uparrow$ & RTA@15$\uparrow$ & MSE$\downarrow$
& EPE$\downarrow$ & 1px$\downarrow$ & 5px$\downarrow$
& EPE$\downarrow$ & APD$\uparrow$
& Atom$\uparrow$ & Comp$\uparrow$ \\
\midrule
  DA3~\cite{depthanything3}  &   $\checkmark$      & 64.58 & 79.04 & 0.080 & 0.620 & 8.16 & 1.11 & 0.306 & 74.4 & 28.9 & 2.36 \\
  Flow3r~\cite{cong2026flow3r}  &$\checkmark$      & 64.17 & 78.83 & 0.088 & 0.615 & 8.07 & 1.10 & 0.262 & 77.5 & 29.4 & 2.25 \\
  VGGT~\cite{wang2025vggt}  &$\checkmark$        & 63.82 & 78.43 & 0.073 & 0.625 & 8.25 & 1.15 & 0.244 & 79.0 & 29.7 & 2.38 \\
  VGGT-$\Omega$~\cite{wang2026vggtomega} &$\checkmark$ & 65.02 & 80.01 & 0.069 & 0.609 & 7.99 & 1.10 & 0.236 & 79.2 & 32.1 & 2.71 \\
\midrule
DINOv2~\cite{oquab2023dinov2}&$\times$   & 49.58 & 70.23 & 0.140 & 0.790 & 14.06 & 1.43 & \second{0.331} & \second{72.7} & 25.3 & \third{2.04} \\
V-JEPA~\cite{bardes2024vjepa} &$\times$  & 52.23 & 73.49 & 0.138 & 0.635 & 10.02 & 1.20 & 0.373 & 70.1 & 24.1 & 1.68 \\
Wan2.1~\cite{wan2025wan} &$\times$  & \third{55.49} & \second{77.31} & \third{0.133} & 0.638 & 12.52 & 1.22 & 0.352 & \third{72.4} & \second{28.7} & 2.01 \\
E-RayZer~\cite{zhao2026erayzer} &$\times$& 51.56 & 74.05 & 0.138 & \second{0.631} & \third{9.21} & \third{1.16} & 0.399 & 67.6 & \third{28.6} & \second{2.12} \\
RayDer~\cite{prestel2026rayderscalableselfsupervisednovel} &$\times$   & \second{57.23} & \third{77.30} & \second{0.104} & \third{0.634} & 9.34 & \third{1.16} & \third{0.351} & 65.0 & \second{28.7} & 2.03 \\
UFM~\cite{zhang2025ufm}  &$\times$    & 49.22 & 69.83 & 0.139 & \best{0.629} & \second{9.15} & \second{1.14} & 0.389 & 68.6 & 26.1 & 1.88 \\
\textbf{Ours}&$\times$ & \best{62.30} & \best{78.40} & \best{0.098} & \best{0.629} & \best{8.41} & \best{1.13} & \best{0.255} & \best{73.4} & \best{31.0} & \best{2.50} \\
\bottomrule
\end{tabular}}
% auto-fit to \textwidth: measure at 6pt spacing, spread the slack over the metric-column gaps only
\setlength{\tabcolsep}{6pt}\sbox0{\featuretab}%
\setlength{\tabcolsep}{\dimexpr 6pt+(\textwidth-\wd0)/18\relax}%
\featuretab
\vspace{-0.25cm}
\end{table*}

\begin{figure*}[t]
  \centering
  \includegraphics[width=\linewidth]{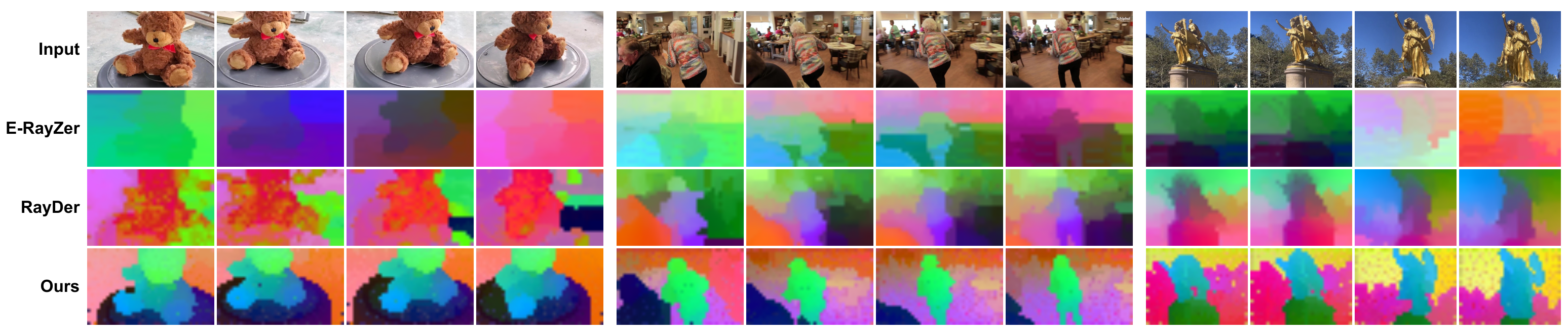}
    \vspace{-6mm}

    \caption{\textbf{UMAP visualization of learned features.}
    Features of all views of a scene are jointly projected to RGB, so the same color denotes the same feature across views.
    E-RayZer and RayDer vary across views, while ours stay consistent.}
    
  \label{fig:features}
  \vspace{-0.35cm}
\end{figure*}

\vspace{1.5mm}
\noindent \textbf{Correspondence supervision.} 
We pre-train our multi-view backbone $f_\theta$ via predicting dense correspondences between frame pairs.
Following Flow3r~\cite{cong2026flow3r}, we attach a factored prediction head that predicts dense correspondence from a source frame $i$ to a target frame $j$ using the patch tokens of frame $i$ and only the camera token of frame $j$:
\begin{equation}
  \hat{\mathbf{u}}_{i \to j} = \Phi_{\text{corr}}(\mathbf{F}_i, \mathbf{c}_j),
\end{equation}
where $\Phi_{\text{corr}}$ applies an MLP to each token of $\mathbf{F}_i$ concatenated with $\mathbf{c}_j$, followed by a DPT head~\cite{ranftl2021vision}.

With the target frame represented only by its camera token, the correspondence must be inferred from the geometry of the source and the pose of the target, which guides $f_\theta$ to learn scene geometry and camera motion~\cite{cong2026flow3r}.
We train $f_\theta$ and the head jointly with a robust regression loss~\cite{edstedt2024roma}, supervised by pseudo-labels from UFM~\cite{zhang2025ufm}:
\begin{equation}
  \mathcal{L}_{\text{corr}} = \frac{\sum_{p \in \Omega} \mathbf{C}[p]\, \ell_{\text{robust}}\big(\|\hat{\mathbf{u}}_{i \to j}[p] - \mathbf{u}_{i \to j}[p]\|_2\big)}{\sum_{p \in \Omega} \mathbf{C}[p]},
\end{equation}
where $p \in \Omega$ indexes pixels, $\mathbf{u}_{i \to j}[p]$ is the pseudo-ground-truth coordinate of pixel $p$ in frame $j$, $\mathbf{C}$ is the covisibility mask, and $\ell_{\text{robust}}$ is a generalized Charbonnier loss.

\subsection{Controlled Study: Data Scale and Supervision}
\label{sec:pretrain_ablation}

Before scaling up, we validate two design choices in a controlled setting: the choice of supervision, and the effect of the amount of unlabeled data under this supervision.
In both studies, we first pre-train the backbone using MVImgNet~\cite{yu2023mvimgnet} as unlabeled multi-view data. We then attach a camera head and a geometry head to the pre-trained backbone, and train the full model on CO3D~\cite{reizenstein2021common} with 3D labels to predict cameras and pointmaps.
We evaluate camera pose estimation and point-map reconstruction on the in-domain CO3D test split and, zero-shot, on OmniObject3D~\cite{wu2023omniobject3d}.
We use their performance as a measure of the quality of the pre-trained representation.

\vspace{1.5mm}
\noindent \textbf{Choice of supervision.}
We compare three objectives that learn from unlabeled multi-view images: cross-view completion as in CroCo~\cite{weinzaepfel2022croco}, novel view synthesis as in E-RayZer~\cite{zhao2026erayzer}, and dense correspondence.
For each objective, we pre-train a model on the same 10K MVImgNet sequences with an identical training recipe, and then train it on 5K CO3D sequences with 3D labels.
As shown in Table~\ref{tab:pretrain_supervision}, dense correspondence outperforms both alternatives on every metric, in-domain and zero-shot. This suggests that dense correspondence is a more effective pre-training objective for 3D reconstruction.

\begin{table}[t]
\caption{\textbf{Effect of pre-training objective.} All models are pre-trained on 10K MVImgNet sequences and then trained on 5K CO3D sequences with 3D labels. Dense correspondence pre-training outperforms CroCo and NVS on every metric.}
\vspace{-0.2cm}
\label{tab:pretrain_supervision}
\centering
\scriptsize
\renewcommand{\arraystretch}{1.3}
\resizebox{\columnwidth}{!}{%
\begin{tabular}{l cc c cc}
\toprule
\multirow{2}{*}{Pre-training objective}
& \multicolumn{2}{c}{CO3D (in-domain)} &
& \multicolumn{2}{c}{OmniObject3D (zero-shot)} \\
\cmidrule(lr){2-3}\cmidrule(lr){5-6}
& AUC@15$\uparrow$ & MSE$\downarrow$ &
& AUC@15$\uparrow$ & MSE$\downarrow$ \\
\midrule
Cross-view completion &22.71 &0.475 &&2.05 &0.619 \\
Novel view synthesis  &\underline{33.56} &\underline{0.405} &&\underline{3.75} &\underline{0.534} \\
Dense correspondence  &\textbf{40.94} &\textbf{0.365} && \textbf{5.86}&\textbf{0.509} \\
\bottomrule
\end{tabular}%
}
\renewcommand{\arraystretch}{1}
\vspace{-0.3cm}
\end{table}

\vspace{1.5mm}
\noindent \textbf{Scaling unlabeled data.}
With correspondence supervision fixed, we vary the amount of pre-training data using nested subsets of 1K, 10K, and 100K MVImgNet sequences with the same category mixture.
Each model is then trained on 20K CO3D sequences with 3D labels.
As a baseline, we start 3D training directly from DINOv2 without pre-training.
As shown in Table~\ref{tab:static_pretraining}, multi-view pre-training on unlabeled video consistently improves both camera pose estimation and point-map reconstruction over the DINOv2 baseline, and the improvement increases monotonically with the amount of pre-training data.
Notably, the gains are considerably larger on (held-out) OmniObject3D than on the in-domain CO3D test set, indicating the benefit of unlabeled data in improving generalization.

\begin{table}[t]
\caption{\textbf{Effect of pre-training data scale.} All models are trained on 20K CO3D sequences with 3D labels. None denotes DINOv2 initialization without multi-view pre-training.
More pre-training data yields consistent gains, especially zero-shot.}
\vspace{-0.2cm}
\label{tab:static_pretraining}
\centering
\small
\renewcommand{\arraystretch}{1.2}
\resizebox{\columnwidth}{!}{%
\begin{tabular}{l cc c cc}
\toprule
\multirow{2}{*}{Pre-training data}
& \multicolumn{2}{c}{CO3D (in-domain)} &
& \multicolumn{2}{c}{OmniObject3D (zero-shot)} \\
\cmidrule(lr){2-3}\cmidrule(lr){5-6}
& AUC@15$\uparrow$ & MSE$\downarrow$ &
& AUC@15$\uparrow$ & MSE$\downarrow$ \\
\midrule
None          & 53.19 & 0.213 && 13.46 & 0.372 \\
1K MVImgNet   & 60.41 & 0.190 && 19.87 & 0.322 \\
10K MVImgNet  & \underline{62.06} & \underline{0.184} && \underline{21.45} & \underline{0.315} \\
100K MVImgNet & \textbf{63.32} & \textbf{0.176} && \textbf{26.20} & \textbf{0.297} \\
\bottomrule
\end{tabular}%
}
\renewcommand{\arraystretch}{1}
\vspace{-0.3cm}
\end{table}

\subsection{Learning from Large-scale Unlabeled Data}
% title is too long, make it one line
\label{sec:feature_analysis}
Motivated by these results, we scale pre-training beyond MVImgNet.
As listed in Table~\ref{tab:pretrain_data}, we collect unlabeled data from four domains: static scenes, dynamic in-the-wild video, egocentric interaction, and robot manipulation.
We do not use any 3D annotations from these datasets, though we note that our flow teacher~\cite{zhang2025ufm} does use a small public set of 10k 3D labeled scenes for its training.
The model is pre-trained for 225K iterations on 8 H100 GPUs, about 14.5K GPU-hours, with gradient accumulation over 16 steps and a warmup-stable-decay (WSD) learning-rate schedule~\cite{hu2024minicpm}.
We then benchmark the backbone as a visual representation.

\begin{table}[t]
\caption{Multi-view pre-training data. Only RGB frames are used.}
\vspace{-0.2cm}
\label{tab:pretrain_data}
\centering
\small
\setlength{\tabcolsep}{3pt}
\renewcommand{\arraystretch}{1.05}
\resizebox{\columnwidth}{!}{%
\begin{tabular}{@{}lllc r@{}}
\toprule
\textbf{Dataset} & \textbf{Source} & \textbf{Domain} &
\textbf{Dynamic} & \textbf{\#Seq.} \\
\midrule
RealEstate10K~\cite{zhou2018stereo} & Real & Static & $\times$ & 60K \\
DL3DV~\cite{ling2024dl3dv} & Real & Static & $\times$ & 10K \\
MVImgNet~\cite{yu2023mvimgnet} & Real & Static & $\times$ & 220K \\
AerialMegaDepth~\cite{vuong2025aerialmegadepth} & Real/Render & Static & $\times$ & 137 \\
TartanAirV2~\cite{tartanair2020iros} & Synthetic & Static & $\times$ & 1K \\
\midrule
SpatialVID~\cite{wang2026spatialvid} & Real & Dynamic & $\checkmark$ & 316K \\
Panda-70M~\cite{chen2024panda70m} & Real & Dynamic & $\checkmark$ & 2.93M \\
Waymo~\cite{sun2020waymo}& Real & Dynamic & $\checkmark$ & 1K \\
\midrule
Epic-Kitchens~\cite{Damen2018EPICKITCHENS} & Real & Egocentric & $\checkmark$ & 273 \\
Ego4D~\cite{grauman2022ego4dworld3000hours} & Real & Egocentric & $\checkmark$ & 44K \\
EgoDex~\cite{egodex} & Real & Egocentric & $\checkmark$ & 242K \\
Egocentric-10K~\cite{buildaiegocentric10k2025} & Real & Egocentric & $\checkmark$ & 193K \\
\midrule
DROID~\cite{khazatsky2024droid} & Real & Robot & $\checkmark$ & 35K \\
\midrule
\textbf{Total} & -- & -- & -- &\textbf{4.05M} \\
\bottomrule
\end{tabular}%
}
\vspace{-0.2cm}
\end{table}

\vspace{1.5mm}
\noindent \textbf{Protocol.}
We evaluate four tasks that require understanding how the scene and the camera change across views: camera and geometry prediction on Matterport3D~\cite{Matterport3D}, 2D correspondence prediction on StaticThings3D~\cite{schroppel2022benchmark}, 3D scene flow prediction on PointOdyssey~\cite{zheng2023point}, and robot action prediction with the GR00T N1.5 policy~\cite{gr00tn1_2025} on RoboCasa365~\cite{robocasa365}.
For the first three tasks, we attach a standard task-specific head to the backbone and fine-tune both on the task's labeled data.
For action prediction, we follow VGGT-$\Omega$~\cite{wang2026vggtomega} and append the frozen backbone features to the tokens of the GR00T N1.5 policy~\cite{gr00tn1_2025}, which is then trained with its standard protocol.
We compare against backbones pre-trained with image self-supervision (DINOv2~\cite{oquab2023dinov2}), video self-supervision (V-JEPA~\cite{bardes2024vjepa}), video generation (Wan2.1~\cite{wan2025wan}), multi-view self-supervision (E-RayZer~\cite{zhao2026erayzer}, RayDer~\cite{prestel2026rayderscalableselfsupervisednovel}), and pairwise matching (UFM~\cite{zhang2025ufm}, our teacher), and report models trained with large-scale 3D labels as a reference.
Every backbone uses the same head, data, and training recipe, so only the pre-trained weights differ.

\vspace{1.5mm}
\noindent \textbf{Results.}
Table~\ref{tab:feature_all} summarizes the results.
Among backbones pre-trained without 3D labels, ours is the best or on par with the best on every metric across all four tasks.
On 2D flow, it matches its teacher UFM in endpoint error and has fewer pixels with errors above one pixel.
Compared with models trained with large-scale 3D labels, our backbone performs close to DA3, Flow3r, and VGGT on camera and geometry prediction and on 2D flow, achieves a lower scene-flow error than DA3 and Flow3r, and matches or exceeds DA3, Flow3r, and VGGT on action prediction.
These results indicate that pre-training on unlabeled video yields features that transfer consistently across tasks and approach those learned with 3D supervision.

\vspace{1.5mm}
\noindent \textbf{Feature visualization.}
We visualize the features with UMAP~\cite{2018arXivUMAP}, a nonlinear dimensionality reduction method.
The features of all views of a scene are jointly projected to three dimensions and shown as RGB colors, so the same color denotes the same feature in every view (Fig.~\ref{fig:features}).
E-RayZer captures the coarse layout of the scene, while its features vary more across views. RayDer is more consistent and keeps a similar color on the main objects, while the background still varies across views.
In contrast, our features remain largely coherent under changing viewpoints: the teddy bear, the moving person, and the statue each retain a consistent color throughout the sequence.

%% file: sec/4_3d_training.tex
\section{Visual Geometry Learning}
\label{sec:geo}

The pre-training stage (Sec.~\ref{sec:pretrain}) gives us a backbone with features that are already multi-view-aware. The next question is how effectively these features can be adapted to actual geometry tasks. We therefore introduce 3D training by attaching a camera head and a geometry head to the pre-trained backbone, and train on only 50K publicly available 3D-labeled sequences, whereas state-of-the-art models use millions. This small training scale has another useful consequence. Short ablation runs can approximate full-training results more reliably than when starting from an image-pretrained backbone (e.g. DINOv2), enabling efficient and reliable studies of architectural and training choices. The rest of the section follows this accordingly. We first establish a shared setup (Sec.~\ref{sec:geo_setup}), then use controlled ablations to converge on the best design (Sec.~\ref{geo_study}), and finally scale the chosen model up to a full training run and evaluate it against the state of the art (Sec.~\ref{sec:geo_final}).

\vspace{-1mm}
\subsection{Setup}
\vspace{-1mm}
\label{sec:geo_setup}

Starting from the multi-view backbone $f_\theta$ pre-trained in Sec.~\ref{sec:pretrain}, we discard its 2D correspondence head and define two new heads for camera and geometry prediction. Given a sequence of $N$ frames $\{\mathbf{I}_i\}_{i=1}^{N}$, each of resolution $H \times W$, the camera head predicts a camera-to-world pose $\hat{\mathbf{P}}_i \in SE(3)$ and a field of view $\hat{\alpha}_i$, where $\hat{\mathbf{P}}_i$ is a homogeneous transformation comprising a rotation $\hat{\mathbf{R}}_i \in SO(3)$ and translation $\hat{\mathbf{t}}_i \in \mathbb{R}^3$. The geometry head predicts a dense point map $\hat{\mathbf{X}}_i \in \mathbb{R}^{H \times W \times 3}$ for each frame, representing the 3D position of each pixel in its local camera coordinate system. Following this formulation, specific design choices are explored in Sec.~\ref{geo_study}.

\begin{table}[t!]
\caption{Our 3D training data pool, with sequence counts, label sources, scene types, and default sampling probabilities.}
\vspace{-0.2cm}
\label{tab:training_datasets}
\centering
\small
\setlength{\tabcolsep}{3pt}
\renewcommand{\arraystretch}{1.05}
\resizebox{\columnwidth}{!}{%
\begin{tabular}{@{}lrllr@{}}
\toprule
\textbf{Dataset} & \textbf{\#Seq.} & \textbf{Data type} & \textbf{Scene} & \textbf{Sampling (\%)} \\
\midrule
DynamicReplica~\cite{karaev2023dynamicstereo} & 966 & Synthetic & Dynamic & 4.95 \\
EDEN~\cite{le2021eden} & 659 & Synthetic & Static & 4.09 \\
Hypersim~\cite{roberts2021hypersim} & 613 & Synthetic & Static & 3.94 \\
MatrixCity~\cite{li2023matrixcity} & 260 & Synthetic & Static & 2.57 \\
MegaSynth~\cite{jiang2025megasynth} & 15,099 & Synthetic & Static & 19.57 \\
MVS-Synth~\cite{huang2018deepmvs} & 106 & Synthetic & Static & 1.64 \\
OmniWorld~\cite{zhou2025omniworld} & 10,187 & Synthetic & Dynamic & 16.08 \\
Syn4D~\cite{jiang2026syn4d} & 4,039 & Synthetic & Dynamic & 10.12 \\
TartanAirV2~\cite{tartanair2020iros} & 1,003 & Synthetic & Static & 5.05 \\
TartanGround~\cite{patel2025tartanground} & 377 & Synthetic & Static & 3.09 \\
Virtual KITTI 2~\cite{cabon2020vkitti2} & 80 & Synthetic & Dynamic & 1.42 \\
\midrule
ARKitScenes~\cite{baruch2021arkitscenes} & 4,489 & LiDAR & Static & 7.12 \\
ScanNet~\cite{dai2017scannet} & 446 & RGB-D & Static & 3.36 \\
ScanNet++~\cite{yeshwanth2023scannet++} & 856 & LiDAR & Static & 4.66 \\
CO3Dv2~\cite{reizenstein2021common} & 3,496 & COLMAP & Static & 3.14 \\
DL3DV~\cite{ling2024dl3dv} & 7,464 & COLMAP & Static & 9.18 \\

\midrule
\textbf{Total} & \textbf{50,140} & -- & -- & \textbf{100.00} \\
\bottomrule
\end{tabular}%
}
\vspace{-0.3cm}
\end{table}

\vspace{1.5mm}
\noindent \textbf{Training data.}
To keep our 3D training stage fully reproducible, we construct a training set of 50K sequences drawn from 16 publicly available datasets, spanning synthetic and real-world data as well as static and dynamic scenes, as shown in Table~\ref{tab:training_datasets}. The real-world datasets differ in the source of their geometry annotations. ARKitScenes, ScanNet, and ScanNet++ provide geometry captured by LiDAR or RGB-D sensors, while CO3Dv2 and DL3DV provide COLMAP-based reconstructions. As noted in prior work~\cite{depthanything3,li2018megadepth}, COLMAP-derived depth can be noisy and incomplete. We therefore restrict geometry supervision on real-world data to sensor-based annotations, while retaining COLMAP-based datasets for camera supervision only. During training, we sample a dataset $d$ containing $N_d$ sequences with probability proportional to $\beta_d\sqrt{N_d}$, where $\beta_d = 2/3$
for DL3DV and ARKitScenes, $\beta_d = 1/3$ for CO3Dv2, and $\beta_d = 1$ otherwise. This sampling strategy results in a mixture of 72.5\% synthetic and 27.5\% real-world sequences.

\begin{table*}[t]
\caption{\textbf{Quantitative comparison with state-of-the-art feed-forward visual geometry models.}
We report the average performance over several datasets for camera, depth, and geometry prediction.
\colorbox{rankfirst}{Best}, \colorbox{ranksecond}{second-best}, and \colorbox{rankthird}{third-best} results are highlighted. \#Seq.\ denotes the number of 3D-labeled training sequences.
Using only 50K publicly available 3D-labeled sequences for training, OpenVGL achieves competitive performance in camera pose estimation across both static and dynamic scenes while achieving the best results in depth prediction and 3D geometry reconstruction.}

\vspace{-0.2cm}
\label{tab:main_results}
\centering
\footnotesize
% connected color blocks: fill whole cells instead of padded \colorbox
\def\best#1{\cellcolor{rankfirst}#1}%
\def\second#1{\cellcolor{ranksecond}#1}%
\def\third#1{\cellcolor{rankthird}#1}%
\renewcommand{\arraystretch}{1.12}
\newcommand{\maintab}{%
\begin{tabular}{lr*{8}{r}}
\toprule
\textbf{Method}
& \textbf{3D labels}
& \multicolumn{2}{c}{\textbf{Static camera}}
& \multicolumn{2}{c}{\textbf{Dynamic camera}}
& \multicolumn{2}{c}{\textbf{Depth}}
& \multicolumn{2}{c}{\textbf{Geometry}} \\
\cmidrule(lr){2-2}
\cmidrule(lr){3-4}
\cmidrule(lr){5-6}
\cmidrule(lr){7-8}
\cmidrule(l){9-10}
& \#Seq.
& AUC@3 (\%) $\uparrow$
& AUC@30 (\%) $\uparrow$
& AUC@3 (\%) $\uparrow$
& AUC@30 (\%) $\uparrow$
& AbsRel $\downarrow$
& $\delta_{1.25}$ (\%) $\uparrow$
& MSE $\downarrow$
& F@5\% (\%) $\uparrow$ \\
\midrule
D\'ej\`aView~\cite{burzio2026dejaview} & 167K
& 49.21 & 88.63 & 21.06 & 75.10
& 0.0349 & 97.53
& 0.0503 & 90.95 \\
MapAnything~\cite{keetha2026mapanything} & 180K
& 20.85 & 74.79 & 6.33 & 57.41
& 0.0401 & 97.69
& 0.0700 & 88.18 \\
CUT3R~\cite{cut3r} & 240K
& 15.28 & 70.51 & 7.25 & 57.43
& 0.0472 & 96.11
& 0.1011 & 81.98 \\
VGGT~\cite{wang2025vggt} & 400K
& 40.77 & 80.15 & 19.01 & 70.53
& 0.0435 & 96.16
& 0.0648 & 84.85 \\
$\pi^3$~\cite{wang2025pi} & $\geq$500K
& 52.43 & 88.82
& 19.05 & 72.12
& \third{0.0279} & \third{98.08}
& \third{0.0363} & \third{93.29} \\
Flow3r~\cite{cong2026flow3r} & $\geq$520K
& 49.36 & 88.48 & 21.52 & 74.08
& 0.0286 & 97.92
& 0.0393 & \second{93.82} \\
$\pi^4$~\cite{wang2026pi4} & $\geq$1M
& \third{55.93} & \best{90.63}
& 25.32 & 71.45
& \second{0.0276} & \best{98.27}
& \second{0.0357} & 91.39 \\
DA3-Giant~\cite{depthanything3} & 1.2M
& 52.82 & 86.38
& \second{33.27} & \third{78.27}
& 0.0339 & 97.80
& 0.0447 & 89.65 \\
VGGT-$\Omega$~\cite{wang2026vggtomega} & 4M
& \second{56.53} & \third{89.74}
& \best{35.06} & \best{79.76}
& 0.0375 & 97.37
& 0.0547 & 90.32 \\
\midrule
\textbf{OpenVGL (Ours)} & \textbf{50K}
& \best{61.36} & \second{90.36}
& \third{30.67} & \second{78.93}
& \best{0.0264} & \best{98.27}
& \best{0.0331} & \best{93.92} \\
\bottomrule
\end{tabular}}
% auto-fit to \textwidth: measure at 6pt spacing, spread the slack over all column gaps
\setlength{\tabcolsep}{6pt}\sbox0{\maintab}%
\setlength{\tabcolsep}{\dimexpr 6pt+(\textwidth-\wd0)/20\relax}%
\maintab
\vspace{-0.3cm}
\end{table*}

\vspace{1.5mm}
\noindent \textbf{Objective.}
For 3D training, we build on the loss framework of $\pi^3$~\cite{wang2025pi}, jointly supervising geometry and camera predictions with
\begin{equation}
    \mathcal{L} = \mathcal{L}_{\mathrm{geo}} + \lambda_c \mathcal{L}_{\mathrm{cam}},
\end{equation}
where $\lambda_c$ balances the two losses. The geometry loss is defined as
\begin{equation}
    \mathcal{L}_{\mathrm{geo}} =
    \sum_{i,p\in M_i}
    w_i[p]
    \left\|s^\ast\hat{\mathbf{X}}_i[p]
    -\mathbf{X}_i[p]\right\|_1
    + \mathcal{L}_{\mathrm{normal}},
\label{eq:lgeo}
\end{equation}
where the sum is averaged over valid pixels, $M_i$ denotes the set of valid pixels in frame $i$, $w_i$ denotes inverse-depth weights, and $\mathcal{L}_{\mathrm{normal}}$ penalizes surface normal errors. The per-sequence scale factor $s^\ast$ aligns predicted and ground-truth points to account for global scale ambiguity, and is also applied to camera translations.

For camera supervision, we follow the permutation-equivariant pose formulation of $\pi^3$~\cite{wang2025pi}, with an additional field-of-view loss:
\begin{equation}
\mathcal{L}_{\mathrm{cam}} =
\sum_{i\ne j}
\left[
\lambda_t\mathcal{H}(\Delta\mathbf{t}_{ij})
+\theta_{ij}
+\lambda_f\mathcal{H}(\Delta\alpha_i)
\right],
\label{eq:lcam}
\end{equation}
where $\Delta\mathbf{t}_{ij}=s^\ast\hat{\mathbf{t}}_{ij}-\mathbf{t}_{ij}$ denotes the relative translation error, $\Delta\alpha_i=\hat{\alpha}_i-\alpha_i$ denotes the field-of-view error, $\theta_{ij}$ is the relative geodesic rotation error, and $\mathcal{H}$ is the Huber loss. The sum is averaged over ordered frame pairs.

\vspace{1.5mm}
\noindent \textbf{Evaluation.}
We follow VGGT-$\Omega$~\cite{wang2026vggtomega} for camera pose and depth evaluation, and $\pi^3$~\cite{wang2025pi} for geometry alignment using similarity transformation and iterative closest point (ICP). Each sequence uses ten RGB frames resized to 512 or 518 pixels on the longer side, depending on patch size. We report pose AUC@3/30, depth AbsRel and $\delta_{1.25}$, and radius-normalized MSE and F@5\% for geometry, with all metrics averaged equally across datasets.

\begin{figure}[H]
  \centering
  \vspace{-2mm}
  \includegraphics[width=\columnwidth]{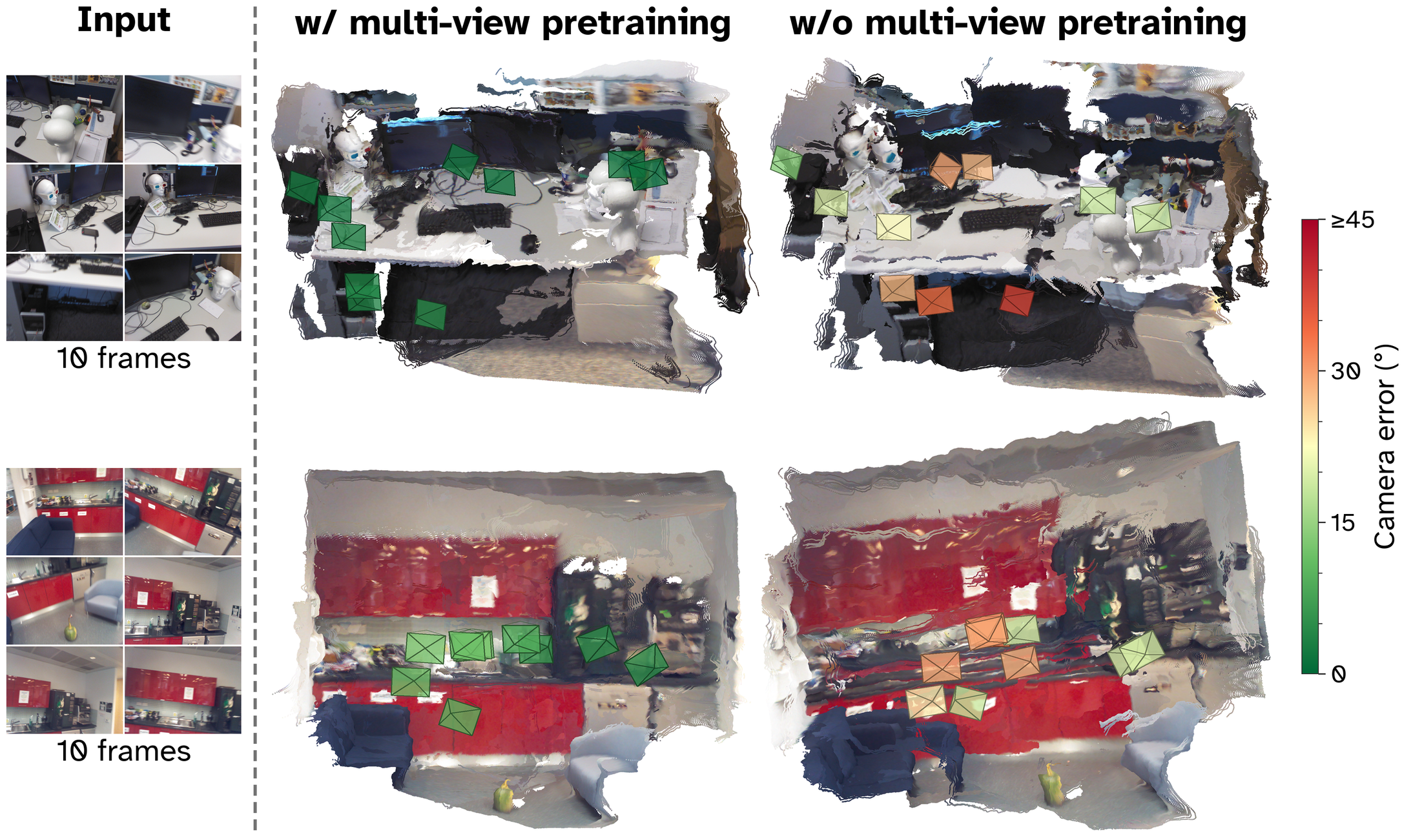}
  \vspace{-6mm}
    \caption{\textbf{Multi-view pre-training aids visual geometry learning.} With identical 5K-step training, ours yields more coherent geometry and lower pose errors than DINOv2 initialization. Camera colors show mean pairwise pose error against ground truth.}
  \label{fig:ablation}
  \vspace{-0.3cm}
\end{figure}

\vspace{-1mm}
\subsection{Design Choices for 3D Training}
\vspace{-1mm}
\label{geo_study}

With the shared setup in place, we systematically study design choices before launching the full training run. Here, we use a reduced training schedule of 3K steps with the backbone frozen, followed by 2K steps of end-to-end training, with gradient accumulation over 8 steps. Further training details are provided in the appendix. We start from the default choices in $\pi^3$ (prediction heads and training objectives), and organize our study into three parts. (1) First, we investigate the camera and geometry head architectures and explore how to estimate the global scale factor $s^\ast$ given our choice of training datasets. (2) Second, we study permutation-equivariant relative-pose supervision for camera prediction. (3) Third, we assess how much multi-view pre-training contributes to downstream 3D performance.

\begin{figure*}[t]
  \centering
  \includegraphics[width=\linewidth]{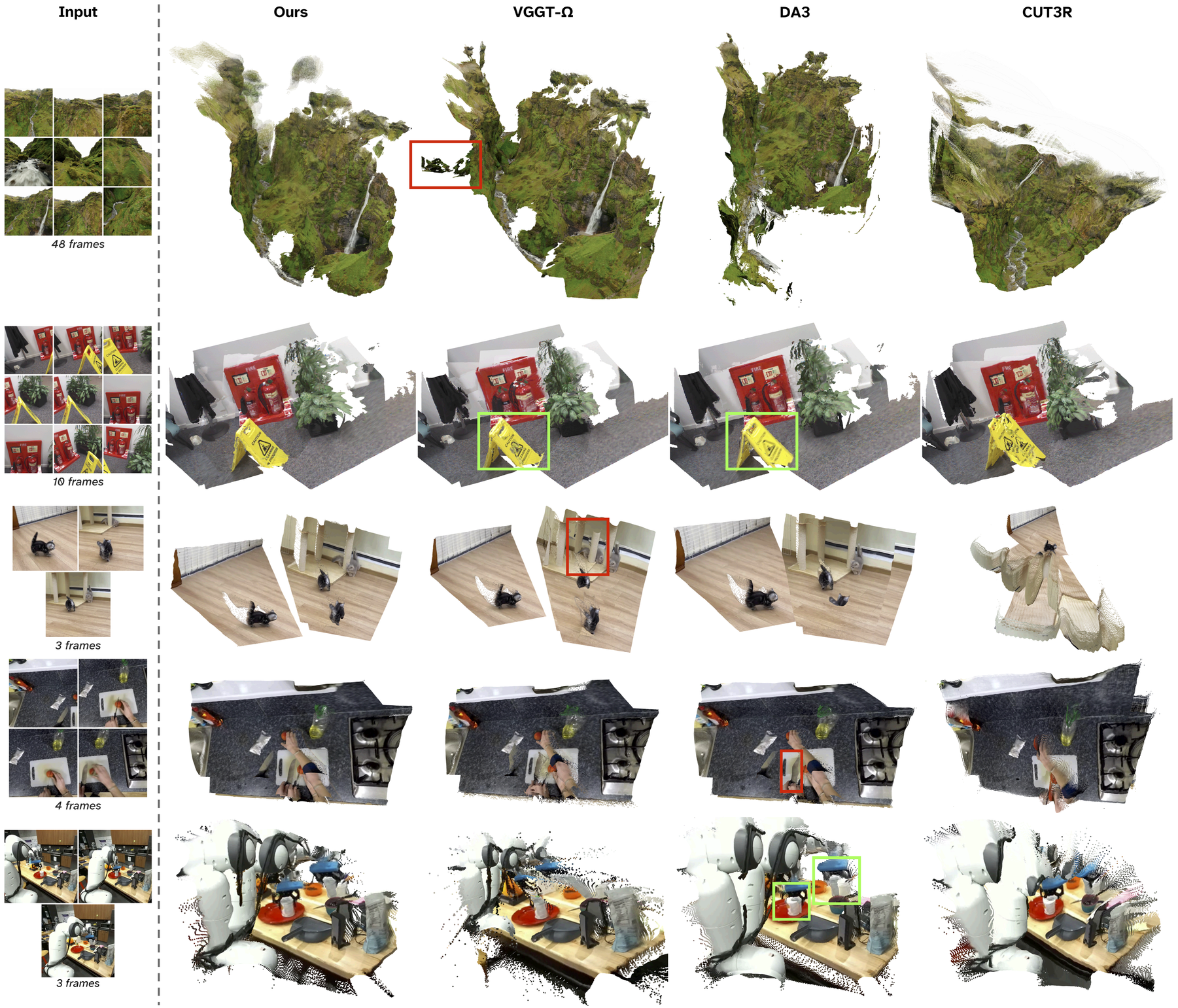}
    \vspace{-6mm}
    \caption{\textbf{Qualitative comparisons with leading feed-forward models.}
    Reconstructions from our model, VGGT-$\Omega$~\cite{wang2026vggtomega}, DA3~\cite{depthanything3}, and CUT3R~\cite{cut3r} on static, dynamic, egocentric, and robotic scenes, from 3 to 48 input frames.
    Colored boxes mark baseline artifacts such as floating fragments, duplicated objects, and distorted hands.
    Despite far less 3D-labeled training data, our model yields complete, coherent geometry across all categories, preserving the global structure of large scenes and keeping moving objects consistent across frames.}
  \label{fig:visual_comp}
  \vspace{-0.3cm}
\end{figure*}

\begin{table}[t]
\centering
\caption{
\textbf{Ablation of 3D training design choices.}
Each variant modifies one component of a reference configuration, indicated in the Configuration column.
Variant D achieves the best geometry performance and is selected as our final model configuration.
}
\label{tab:ablation_design}
\vspace{-0.15cm}
\footnotesize
\setlength{\tabcolsep}{4pt}
\renewcommand{\arraystretch}{1.15}
\begin{tabular*}{\columnwidth}{@{\extracolsep{\fill}}clrr@{}}
\toprule
\textbf{Variant} & \textbf{Configuration}
& \textbf{MSE}$\downarrow$
& \textbf{F@5\% (\%)}$\uparrow$ \\
\midrule
A & $\pi^3$-style transformer heads
& 0.0442 & 90.40 \\
B & A w/ DPT geometry head
& 0.0391 & 91.08 \\
C & B w/ MLP camera head
& 0.0478 & 88.73 \\
D & B w/ point-derived scale
& \textbf{0.0370} & \textbf{91.49} \\
E & D w/o relative-pose supervision
& 0.0384 & 90.97 \\
F & D w/o multi-view pre-training
& 0.3457 & 54.86 \\
\bottomrule
\end{tabular*}
\vspace{-0.4cm}
\end{table}

\vspace{1mm}
\noindent \textbf{Prediction heads and scale alignment.}
We first adopt the head architecture of $\pi^3$~\cite{wang2025pi}, which uses lightweight transformers for both camera and geometry prediction. For geometry, we compare this design with a DPT head, as adopted in prior work~\cite{wang2025vggt,depthanything3}, which aggregates intermediate  features rather than relying solely on final-layer features. As shown in Table~\ref{tab:ablation_design} (variant B vs. A), this improves geometry reconstruction. We also examine a MLP camera head used in prior work~\cite{wang2025vggt,depthanything3,wang2026vggtomega}, but find that it degrades performance, so we retain the transformer camera head.

We next study scale alignment for the scale-invariant training objective. Specifically, $\pi^3$~\cite{wang2025pi} uses a scale estimated through geometry alignment (Eq. \ref{eq:lgeo}) for camera supervision (Eq. \ref{eq:lcam}). Our baseline follows CUT3R~\cite{cut3r} in estimating this scale from camera poses on COLMAP-based datasets, where geometry supervision is not applied. In variant D, we use noisy COLMAP-derived depth solely for scale estimation, without supervising geometry, and find that this improves consistency between camera and geometry predictions, leading to better 3D reconstruction.

\vspace{1mm}
\noindent \textbf{Anchor-based vs. relative-pose supervision.}
Prior work~\cite{wang2025vggt,wang2026vggtomega,depthanything3} commonly anchors camera predictions to the first frame using a special camera token. Instead, we find that the permutation-equivariant pose prediction of $\pi^3$~\cite{wang2025pi}, with all-pairs relative-pose supervision and no privileged reference frame improves camera learning. As shown in Table~\ref{tab:ablation_design}, variant E, which uses first-frame pose supervision instead, degrades geometry reconstruction.

\vspace{1mm}
\noindent \textbf{Multi-view pre-training.}
Finally, we assess the contribution of multi-view pre-training by replacing our backbone with DINOv2 initialization~\cite{oquab2023dinov2}. As shown in Table~\ref{tab:ablation_design}, this substantially degrades geometry reconstruction, producing less coherent 3D structures, as visualized in Fig.~\ref{fig:ablation}. These results highlight the importance of multi-view pre-training for learning geometry-aware representations that can be efficiently adapted to downstream 3D prediction.

\vspace{-1mm}
\subsection{Data-efficient State-of-the-art Reconstruction}
\vspace{-1mm}
\label{sec:geo_final}

Based on the design choices explored in Sec.~\ref{geo_study}, we select variant D as our final configuration \ie using a DPT head for geometry, a transformer head for cameras, and a permutation and scale-invariant loss with geometry-derived scale alignment. We train this model on our 50K-sequence 3D data pool for 60K steps, with the backbone frozen for the first 5K steps, followed by 55K steps of end-to-end training. This stage requires only 2.6K H100 GPU-hours on 8 NVIDIA H100 GPUs. We subsequently train a DPT confidence head with the rest of the model frozen. Further training details are provided in the appendix.

\vspace{1mm}
\noindent \textbf{Quantitative results.}
We benchmark our final model against nine state-of-the-art feed-forward visual geometry models, evaluating all baselines using their released weights under the same protocol (Sec.~\ref{sec:geo_setup}) and report the average performance across a mix of datasets. As shown in Table~\ref{tab:main_results}, despite using only 50K publicly available 3D-labeled sequences, roughly 1.25\% of those used by VGGT-$\Omega$ and 4\% of those used by DA3, our model achieves the best performance in static camera pose estimation at AUC@3, depth prediction, and 3D geometry reconstruction. It also remains competitive on dynamic scenes, ranking second in AUC@30 and third in AUC@3, despite the relatively small proportion of dynamic sequences in our training data.

Notably, the entire OpenVGL pipeline, including multi-view pre-training and 3D training, requires only 17.1K H100 GPU-hours, approximately 56\% of the compute reported for DA3-Giant~\cite{depthanything3} and less than 27\% of the training budget for VGGT-$\Omega$~\cite{wang2026vggtomega}. Together, these results demonstrate that multi-view pre-training on unlabeled videos can substantially reduce the need for large-scale 3D supervision while achieving state-of-the-art visual geometry prediction.

\vspace{1mm}
\noindent \textbf{Qualitative results.}
We further compare our model with three baselines on in-the-wild sequences, as shown in Fig.~\ref{fig:visual_comp}, spanning static, dynamic, egocentric, and robotic scenes. We also vary the number of input frames and scene complexity, ranging from indoor rooms to drone flights through mountain valleys. Our model produces coherent 3D reconstructions across these settings, while baselines often fail to recover consistent geometry or exhibit artifacts, particularly with more input frames (rows 1--2) or limited view overlap (row 3). These results demonstrate the strong generalization of our model to challenging in-the-wild scenarios.

%% file: sec/5_conclusion.tex
\vspace{-2mm}
\section{Conclusion}
\vspace{-2mm}
We presented OpenVGL, a fully open and data-efficient pipeline for visual geometry learning that decouples multi-view pre-training from 3D supervision. By pre-training on large-scale unlabeled videos using dense correspondence prediction as the sole objective, we learn multi-view representations that generalize across diverse downstream tasks and can be efficiently adapted for 3D prediction. With only 50K publicly available 3D-labeled sequences, our model matches or outperforms state-of-the-art models trained on millions of labeled sequences. Beyond reducing the dependence on large-scale 3D supervision, our approach enables reproducible and systematic studies of visual geometry models and their design choices. We hope this paradigm provides a practical foundation for further scaling, understanding, and improving visual geometry learning.

\paragraph{Acknowledgements.}
This research is based on work supported in part by the Office of the Director of National Intelligence (ODNI), Intelligence Advanced Research Projects Activity (IARPA), via 56000026C0024. The views and conclusions contained herein are those of the authors and should not be interpreted as necessarily representing the official policies, either expressed or implied, of ODNI, IARPA, or the U.S. Government. The U.S. Government is authorized to reproduce and distribute reprints for governmental purposes notwithstanding any copyright annotation therein. This work was also supported in part by an NVIDIA academic grant. We used Bridges-2 at the Pittsburgh Supercomputing Center through allocation CIS250061 from the Advanced Cyberinfrastructure Coordination Ecosystem: Services \& Support (ACCESS) program, which is supported by National Science Foundation grants \#2138259, \#2138286, \#2138307, \#2137603, and \#2138296. We also used computational resources provided by the Cornell G3 AI computing cluster, with access supported in part by the Cornell AI Initiative. We gratefully acknowledge the use of research computing resources provided by the Empire AI~\cite{Bloom2025EmpireAI} Consortium, Inc., with support from Empire State Development of the State of New York, the Simons Foundation, and the Secunda Family Foundation.

%% file: sec/X_suppl.tex
\clearpage
\setcounter{page}{1}
\maketitlesupplementary

\appendix

\section*{Overview}

The supplementary material includes sections as follows:
\begin{itemize}
    \item \textbf{Section \ref{sec:A}}: Multi-view pre-training.
    \item \textbf{Section \ref{app:visual_geometry}}: Visual geometry learning.
\end{itemize}

\section{Multi-view Pre-training}
\label{sec:A}

In this section, we provide details of our multi-view pre-training and the experiments built on it.
Sec.~\ref{sec:A_impl} describes the architecture and training recipe for the multi-view pre-training of \ours{}.
Sec.~\ref{sec:A_feat} describes the downstream tasks used to compare pre-trained representations, namely camera and geometry prediction, 2D flow, 3D scene flow, and robot action prediction.
Sec.~\ref{sec:A_ablation} gives the settings of the ablations on the pre-training objective and data scale.

\subsection{Implementation Details}
\label{sec:A_impl}
We describe the architecture of our model $f_\theta$ and the dense correspondence head, followed by the pre-training recipe.

\paragraph{Architecture.} 
Our model $f_\theta$ follows the multi-view transformer design of Depth Anything 3~\cite{depthanything3} and is initialized from DINOv2 ViT-g/14~\cite{oquab2023dinov2}.
The first 13 blocks apply frame-wise self-attention, and the remaining blocks alternate between frame-wise and global attention across all frames.
We use a single learnable camera token shared across all frames.
We take patch tokens $\mathbf{F}_i$ and camera tokens $\mathbf{c}_i$ from blocks 19, 27, 33, and 39.
The dense correspondence head follows Flow3r~\cite{cong2026flow3r}: it concatenates each patch token of $\mathbf{F}_i$ with $\mathbf{c}_i$ and $\mathbf{c}_j$, projects it with an MLP, and fuses the four feature levels with a DPT decoder~\cite{ranftl2021vision} to predict $\hat{\mathbf{u}}_{i\to j}$ at full resolution.

\paragraph{Training Details.} We pre-train on 8 H100 GPUs in two stages, using AdamW with learning rates of $2\times10^{-4}$ for $f_\theta$ and $4\times10^{-4}$ for the correspondence head.
In the first stage, we train for 400K iterations without gradient accumulation, with up to 24 frames per GPU and a linear warmup followed by cosine decay.
In the second stage, each GPU processes 3 sequences of 8 frames, and we train for 200K iterations with gradients accumulated over 16 steps, using a warmup-stable-decay schedule~\cite{hu2024minicpm} that decays over the last 5K iterations.
For each sequence, we sample 8 frame pairs for supervision.
In total, this amounts to 225K iterations at an effective batch size of 16 steps, as reported in the main paper.

\subsection{Feature analysis}
\label{sec:A_feat}
To compare pre-trained representations, we attach a task-specific head to each pre-trained model and evaluate it on four downstream tasks.
Unless noted otherwise, the pre-trained model is fine-tuned jointly with the head, and all models share the same head, training data, and schedule for a given task.
Some tasks read a per-view camera token; for models without one, we use the mean of the patch tokens instead.

\paragraph{Camera and geometry prediction.}
We attach a DPT head~\cite{ranftl2021vision} that predicts a local point map for each view, and a lightweight MLP camera head that predicts rotation, translation, and field of view from each view's camera token.
Following Flow3r~\cite{cong2026flow3r}, the geometry loss is a scale-aligned $\ell_1$ loss on the point maps, and the camera loss supervises the relative rotation, translation, and field of view of all view pairs.
We train on Matterport3D~\cite{Matterport3D} with 2--24 views per sample for 100K iterations on 2 NVIDIA RTX PRO 6000 Blackwell GPUs, using AdamW with learning rates of $5{\times}10^{-5}$ for the heads and $10^{-5}$ for the backbone.
We evaluate on the 366 regions of the Matterport3D~\cite{Matterport3D} test scenes with 8 views each, and report pose AUC@15 and RTA@15 over all view pairs and point-map MSE.

\paragraph{2D flow.}
Given two images of a static scene, the task is to predict, for every pixel of the first image, its 2D displacement to the second and whether it is covisible.
We use the decoder of UFM~\cite{zhang2025ufm}, replacing its DINOv2 encoder with the backbone under evaluation: a 12-layer transformer applies joint self-attention over the patch tokens of both views, and two DPT heads~\cite{ranftl2021vision} predict the displacement and covisibility.
Backbone and decoder are trained jointly with UFM's~\cite{zhang2025ufm} objective, a robust regression loss on covisible pixels plus a covisibility cross-entropy.
We train on StaticThings3D~\cite{schroppel2022benchmark}, using the image pairs curated by DUSt3R~\cite{wang2023DUSt3R}, hold out 45 of its 2,250 sequences for evaluation, and report the end-point error and outlier rates on covisible pixels.

\paragraph{3D scene flow.}
Given $N$ frames of a dynamic scene, the task is to predict the
3D displacement of every pixel of a query frame to every other frame, expressed in the
query camera frame. We attach the motion decoder of 4RC~\cite{luo20264rc}, in which the query frame's patch tokens cross-attend to each target frame's patch tokens and a DPT head regresses
per-pixel displacement and confidence; we replace 4RC's time token with the target
frame's camera token. Following 4RC, the loss is a confidence-weighted $\ell_2$ loss on the scale-normalized displacements and on their temporal differences, with sparse
supervision on the highest-motion pixels in 80\% of iterations. We train on PointOdyssey~\cite{zheng2023point} with 4--12 frames per sample and frame intervals of 1--5
for 137.5K iterations on a single H100 GPU, using AdamW with learning rates of
$5\times10^{-5}$ for the head and $5\times10^{-6}$ for the backbone. We evaluate on 100 clips from the
PointOdyssey~\cite{zheng2023point} test split, and report 3D
end-point error and the average percentage of points within $\{0.1, 0.3, 0.5, 1.0\}$\,m
(APD) on dynamic points.

\paragraph{Robot action prediction.}
Recent work uses reconstruction models as geometric
encoders for vision-language-action (VLA) policies~\cite{sun2026geovla,spatialforcing2025}.
We follow the idea of VGGT-$\Omega$~\cite{wang2026vggtomega} and add each frozen backbone as an extra visual input
to the GR00T N1.5 policy~\cite{gr00tn1_2025}: its patch tokens are pooled to a $4\times4$ grid per camera
view, projected by a two-layer MLP, and appended to the tokens read by the action head,
which predicts 16-step action chunks with flow matching. We fine-tune the policy on the
human demonstrations of the 300 pretraining tasks of RoboCasa365~\cite{robocasa365} for 120K iterations on a single GPU with a batch size of 16, using AdamW with a peak learning rate of $3\times10^{-5}$ and a cosine schedule with 5\% warm-up, keeping the language model frozen. We evaluate on the 34 target tasks (18 seen atomic and 16 seen composite) with 50 episodes per task, and report task success rates. 

\subsection{Ablation study}
\label{sec:A_ablation}
We provide the experimental settings of the ablations in Sec.~\ref{sec:pretrain_ablation} of the main paper. For efficiency, all ablations use a ViT-B/14 backbone initialized from DINOv2~\cite{oquab2023dinov2}, instead of the ViT-g/14 used in our full model.
\paragraph{Supervision.}
For Tab.~\ref{tab:pretrain_supervision}, we pretrain the ViT-B backbone on the same 10K MVImgNet~\cite{yu2023mvimgnet} sequences with three objectives, each for 50K steps at a constant learning rate followed by a 5K-step cosine decay, on 2 H100 GPUs.
\emph{Dense correspondence} is supervised by UFM~\cite{zhang2025ufm} pseudo-labels.
\emph{Cross-view completion} extends CroCo~\cite{weinzaepfel2022croco} to multiple views: 90\% of the patches in half of the views are masked and reconstructed from the remaining views by a decoder of the same capacity as the correspondence head.
\emph{Novel view synthesis} follows E-RayZer~\cite{zhao2026erayzer} with two ViT-B branches: a pose branch predicts the cameras of 10 views, and a geometry branch predicts pixel-aligned 3D Gaussians from 5 views and their Pl\"ucker rays; the Gaussians are rendered into the other 5 views and supervised with MSE and perceptual losses.
We then transfer only the backbone (for NVS, the pose branch, which takes raw images only), randomly initialize the point and camera heads, post-train on 5K CO3D~\cite{reizenstein2021common} sequences with 10 views per sample for 60K steps on 2 H100 GPUs, and evaluate with the protocol of Tab.~\ref{tab:static_pretraining}.

\paragraph{Pre-training data scaling.}
We build nested subsets of 1K, 10K, and 100K MVImgNet~\cite{yu2023mvimgnet} sequences (1K $\subset$ 10K $\subset$ 100K).
We use stratified sampling with a fixed seed, so all subsets have the same category mixture.
We pretrain on each subset with correspondence supervision only, without 3D labels.
Pretraining runs for 200K iterations on 2 NVIDIA RTX PRO 6000 Blackwell GPUs.
We use AdamW with a learning rate of $5\times10^{-5}$ for the heads and $5\times10^{-6}$ for the encoder.
We then post-train each model on the same 20K CO3D sequences for 400K iterations on the same GPUs.
We use a cosine learning rate schedule with peak values of $5\times10^{-5}$ for the heads and $1\times10^{-5}$ for the encoder.
The baseline follows the same recipe but starts from the DINOv2 weights.
We evaluate the final checkpoints on the CO3D~\cite{reizenstein2021common} test split, and zero-shot on 684 OmniObject3D~\cite{wu2023omniobject3d} objects.

\section{Visual Geometry Learning}
\label{app:visual_geometry}

This section provides code release information (Sec.~\ref{app:code}), implementation and training details (Sec.~\ref{app:geometry_implementation}), evaluation protocols (Sec.~\ref{app:geometry_evaluation}), detailed quantitative results (Sec.~\ref{app:geometry_quantitative}), and additional qualitative results (Sec.~\ref{app:geometry_qualitative}) for our 3D training stage.

\subsection{Code Release}
\label{app:code}
We provide implementation details and links to our
code, model checkpoints, and data preparation instructions
on our project page at \url{https://open-vgl.github.io/}.

\subsection{Implementation Details}
\label{app:geometry_implementation}

We describe how the pre-trained backbone is adapted for geometry and camera prediction, covering the final-model training recipe followed by the controlled ablation setup.

\subsubsection{Final Model Training Setup}
\label{app:geometry_training}

Our final model adopts the configuration selected in Sec.~\ref{geo_study}, combining a DPT geometry head, a transformer camera head, and point-derived scale alignment.

\paragraph{Architecture.}
We initialize the ViT-g/14 backbone $f_\theta$ from multi-view pre-training and replace its correspondence head with geometry and camera heads. Following Sec.~\ref{sec:pretrain_setup}, we denote the backbone's per-frame patch tokens and camera token by $\mathbf F_i$ and $\mathbf c_i$, respectively. The DPT geometry head fuses intermediate patch tokens from blocks $\mathcal B=\{20,28,34,40\}$, concatenating the preceding within-frame output with the current cross-frame output at each selected block. For each pixel $p$, it predicts depth-normalized image-plane coordinates $\hat{\mathbf q}_i[p]\in\mathbb{R}^2$ and log-depth $\hat{\ell}_i[p]$, which together define the camera-local point
\[
\hat{\mathbf X}_i[p]
=
e^{\hat{\ell}_i[p]}
\begin{bmatrix}
\hat{\mathbf q}_i[p]\\
1
\end{bmatrix}.
\]

The camera head processes the final patch tokens $\mathbf F_i$ and camera token $\mathbf c_i$ using a five-layer transformer decoder with width 1024 and 16 attention heads. The decoded patch tokens are pooled into a frame-level representation, from which separate linear readouts predict translation $\hat{\mathbf t}_i$, rotation, and field of view $\hat{\alpha}_i$. The nine-dimensional rotation output is reshaped into a $3\times3$ matrix and projected onto $SO(3)$ using SVD, yielding a valid rotation $\hat{\mathbf R}_i$ that, together with $\hat{\mathbf t}_i$, defines the camera-to-world pose $\hat{\mathbf P}_i$.

 \paragraph{Optimization.}
We train on eight NVIDIA H100 GPUs for 60K optimizer updates, with the backbone frozen for the first 5K updates, followed by 55K updates of end-to-end training. We use AdamW with weight decay 0.05, $\beta_2=0.95$, and $\beta_1$ varying as $0.95\rightarrow0.85\rightarrow0.95$ in a one-cycle schedule. Each training phase follows a cosine learning-rate schedule with a 10\% warm-up, reaching peak learning rates of $5\times10^{-5}$ for the heads and $10^{-5}$ for the backbone. We accumulate gradients over ten microbatches per GPU before each optimizer update. Training primarily uses BF16 precision, while geometry decoding and loss computation are performed in FP32 for numerical stability.

\begin{table*}[t]
\centering
\caption{
\textbf{Controlled ablations of 3D training design choices.}
Each variant modifies one component of the full configuration.
All runs use the same 3K+2K-update schedule with gradient accumulation over eight microbatches.
Metrics are averaged equally across evaluated datasets. The full configuration (ours) achieves the best geometry performance among all variants.
}
\label{tab:app_ablation_design}
\small
\setlength{\tabcolsep}{4pt}
\renewcommand{\arraystretch}{1.15}
\resizebox{\textwidth}{!}{%
\begin{tabular}{@{}cl*{8}{r}@{}}
\toprule
\textbf{Variant} & \textbf{Configuration}
& \multicolumn{2}{c}{Static camera}
& \multicolumn{2}{c}{Dynamic camera}
& \multicolumn{2}{c}{Depth}
& \multicolumn{2}{c}{Geometry} \\
\cmidrule(lr){3-4}
\cmidrule(lr){5-6}
\cmidrule(lr){7-8}
\cmidrule(l){9-10}
&
& AUC@3$\uparrow$ & AUC@30$\uparrow$
& AUC@3$\uparrow$ & AUC@30$\uparrow$
& AbsRel$\downarrow$ & $\delta_{1.25}$ (\%)$\uparrow$
& MSE$\downarrow$ & F@5\% (\%)$\uparrow$ \\
\midrule
A & w/o DPT geometry head
& \textbf{40.96} & \textbf{86.26} & 24.40 & 74.98
& 0.0403 & 97.41 & 0.0460 & 91.24 \\
B & w/o transformer camera head
& 37.68 & 85.65 & 22.89 & 74.51
& 0.0338 & 97.82 & 0.0375 & 91.31 \\
C & w/o point-derived scale alignment
& 40.69 & 85.88 & \textbf{26.23} & \textbf{76.44}
& 0.0337 & \textbf{97.86} & 0.0391 & 91.08 \\
D & w/o relative-pose supervision
& 23.57 & 82.12 & 15.83 & 68.25
& \textbf{0.0334} & \textbf{97.86} & 0.0384 & 90.97 \\
E & w/o multi-view pre-training
& 0.20 & 19.35 & 0.21 & 25.04
& 0.0634 & 95.66 & 0.3457 & 54.86 \\
\midrule
\textbf{Ours} & Full configuration
& 40.55 & 86.07 & 23.32 & 74.37
& 0.0339 & 97.81 & \textbf{0.0370} & \textbf{91.49} \\
\bottomrule
\end{tabular}%
}
\end{table*}

\paragraph{Training objective.}
We jointly supervise geometry and camera predictions using
\[
\mathcal L=\mathcal L_{\mathrm{geo}}+\lambda_c\mathcal L_{\mathrm{cam}}.
\]
To account for global scale ambiguity, we align predicted points to ground truth using a single scale $s^\ast$ per sequence. The same scale is applied to camera translations to keep geometry and camera supervision consistent.

The geometry loss combines point-position and surface-orientation errors:
\[
\mathcal L_{\mathrm{geo}}
=
\sum_{i,p\in M_i}
w_i[p]\left\|s^\ast\hat{\mathbf X}_i[p]-\mathbf X_i[p]\right\|_1
+\mathcal L_{\mathrm{normal}},
\]
where $M_i$ denotes the set of valid pixels in frame $i$, $w_i[p]$ is an inverse-depth weight, and the point errors are averaged over valid pixels. The normal loss encourages agreement between predicted and ground-truth surface orientations. Specifically, we compute unit surface normals $\hat{\mathbf n}_t$ and $\mathbf n_t$ from neighboring points forming each local triangle $t$, and measure their angular difference as
\[
\gamma_t=\arccos(\hat{\mathbf n}_t^\top\mathbf n_t).
\]
The normal loss $\mathcal L_{\mathrm{normal}}$ then aggregates smooth-$\ell_1$ penalties on these angular differences. For camera-only datasets, COLMAP-derived geometry is used solely for scale estimation and does not contribute to the geometry loss.

Camera supervision follows the permutation-equivariant formulation of $\pi^3$~\cite{wang2025pi}, supervising relative poses without selecting a reference frame. For each ordered frame pair $i\ne j$, we compute the predicted and ground-truth relative poses as
\[
\hat{\mathbf P}_{ij}=\hat{\mathbf P}_i^{-1}\hat{\mathbf P}_j,
\qquad
\mathbf P_{ij}=\mathbf P_i^{-1}\mathbf P_j.
\]
We supervise their rotation and translation components, together with the field of view of each frame, using
\[
\mathcal L_{\mathrm{cam}}
=
\sum_{i\ne j}
\left[
\lambda_t\mathcal H(\Delta\mathbf t_{ij})
+\theta_{ij}
+\lambda_f\mathcal H(\Delta\alpha_i)
\right],
\]
where the sum is averaged over all ordered pairs of distinct frames. The translation and field-of-view errors are defined as
\[
\Delta\mathbf t_{ij}=s^\ast\hat{\mathbf t}_{ij}-\mathbf t_{ij},
\qquad
\Delta\alpha_i=\hat\alpha_i-\alpha_i,
\]
while the geodesic rotation error is
\[
\theta_{ij}
=
\arccos\!\left(
\frac{\operatorname{tr}(\hat{\mathbf R}_{ij}^{\top}\mathbf R_{ij})-1}{2}
\right).
\]
All angles are measured in radians, and ground-truth fields of view are derived from the ground-truth camera intrinsics. We use a component-wise mean Huber loss $\mathcal H$ with threshold 0.1 and set $\lambda_c=0.1$, $\lambda_t=100$, and $\lambda_f=0.1$.

\paragraph{Input sampling.}
During training, we vary the number of views while limiting each GPU to 24 images per microbatch. We sample the view count $N$ uniformly from $\{2,\ldots,24\}$ and process $\lfloor24/N\rfloor$ sequences per GPU. We also vary image size and aspect ratio through cropping and resizing, using approximately 100K--255K pixels per image and aspect ratios between 0.5 and 2.0, while ensuring that both image height and width are multiples of 14. We additionally apply augmentations including color jitter, JPEG compression, and downsampling followed by upsampling to improve the model's robustness to variations in appearance and image quality.

\paragraph{Confidence prediction.}
Following the separate confidence-training strategy of prior work~\cite{wang2025pi,wang2026vggtomega}, we freeze the model after 3D training and train a DPT confidence head for 5K updates, initializing it from the geometry head with a single-channel output. For visualization, we reconstruct points by backprojecting predicted depth using intrinsics derived from the predicted fields of view, rather than directly using the predicted point maps, as also explored in VGGT~\cite{wang2025vggt}. We therefore train confidence to assess these backprojected points. Pixels are assigned positive labels when their depth-normalized mean absolute 3D error is below 0.02, and a frozen SegFormer-B0~\cite{xie2021segformer} identifies sky pixels without valid geometry, which are assigned negative labels. We then train the confidence head using binary cross-entropy on these  labels.

Training uses eight GPUs, each processing one sequence of 2--24 views per microbatch, with gradients accumulated over ten microbatches per update. We use AdamW with a peak learning rate of $5\times10^{-5}$, weight decay 0.05, and $(\beta_1,\beta_2)=(0.9,0.95)$, with 200 warm-up updates followed by cosine decay.

\subsubsection{Ablation Training Setup and Additional Results}
\label{app:geometry_ablation_setup}

Our small-scale 3D training setup enables reliable studies of design choices using short ablation runs. The design study in Sec.~\ref{geo_study} and the additional ablations presented here follow the same training protocol. In these additional ablations, we compare individual modifications directly against the full configuration. All variants, including the full-configuration reference, use 3K head-only updates followed by 2K end-to-end updates on eight GPUs, with gradients accumulated over eight microbatches per GPU. All other training settings follow Sec.~\ref{app:geometry_training}.

The head ablations replace the DPT geometry head with a transformer head or the transformer camera head with an MLP. The remaining variants replace point-derived scale with camera-derived scale on camera-only datasets, replace relative-pose supervision with first-frame-referenced supervision, or replace multi-view pre-training with DINOv2 initialization. Table~\ref{tab:app_ablation_design} reports the results.

\paragraph{Transformer geometry head.}
We replace DPT with a $\pi^3$-style five-layer transformer decoder of width 1024 and 16 attention heads, followed by a linear dense-prediction readout. It uses the final backbone features instead of intermediate features, while all other components remain unchanged. This improves camera estimation slightly but degrades depth and geometry prediction, suggesting that aggregating intermediate features is beneficial for dense geometry reconstruction.

\paragraph{MLP camera head.}
We replace the transformer camera head with an MLP operating on each frame's final camera token. Two hidden layers of width 512 with ReLU activations feed separate translation, rotation, and field-of-view readouts, while the rotation representation and supervision remain unchanged. This generally reduces camera estimation accuracy and slightly degrades geometry reconstruction, suggesting that the transformer head may have greater representational capacity for accurate camera pose prediction.

\paragraph{Camera-derived scale.}
For camera-only sources, we estimate scale from predicted and ground-truth camera translations instead of point correspondences, while geometry-supervised sources retain point-derived scale alignment. This improves camera estimation but degrades geometry reconstruction. The camera improvement likely arises from the weaker constraint, as camera predictions can be aligned using their own scale. However, the degradation in geometry suggests that this gain does not translate to better overall reconstruction, highlighting the importance of point-derived scale for maintaining consistency between camera and geometry predictions.

\paragraph{Anchor-based vs. relative-pose supervision.}
We replace all-pairs relative-pose supervision with direct pose supervision in the first camera's coordinate system. A separate learnable reference token, initialized from the shared pre-trained camera token, identifies the first frame. The reference token is updated during the initial 3K updates with the backbone frozen to establish first-frame anchoring, while all other settings remain unchanged. This substantially degrades camera estimation and slightly reduces geometry accuracy, highlighting the benefit of permutation-equivariant relative-pose supervision for faster convergence.

\paragraph{DINOv2 initialization.}
We preserve the multi-view architecture and prediction heads but initialize the backbone from the released DINOv2 ViT-g/14 weights instead of our multi-view pre-trained checkpoint. We load only compatible parameters from DINOv2, while additional parameters, such as the camera token, are initialized from scratch. This leads to substantial degradation across all metrics, demonstrating the importance of multi-view pre-training for efficient adaptation to 3D prediction.

\subsection{Evaluation Protocol and Metrics}
\label{app:geometry_evaluation}

\begin{table}[t]
\centering
\caption{
\textbf{Evaluation datasets and task coverage.}
Data type indicates the source of geometry annotations.
Entries give the number of sequences evaluated for each task.
}
\label{tab:geometry_eval_datasets}
\small
\setlength{\tabcolsep}{3pt}
\renewcommand{\arraystretch}{1.15}
\resizebox{\columnwidth}{!}{%
\begin{tabular}{@{}llrrrr@{}}
\toprule
\textbf{Dataset} & \textbf{Data type}
& \multicolumn{2}{c}{\textbf{Camera pose}}
& \textbf{Depth} & \textbf{Geometry} \\
\cmidrule(lr){3-4}
& & Static & Dynamic & & \\
\midrule
ScanNet++~\cite{yeshwanth2023scannet++} & LiDAR
& 50 & -- & 34 & 34 \\
CO3Dv2~\cite{reizenstein2021common} & COLMAP
& 88 & -- & -- & -- \\
7-Scenes~\cite{shotton2013scene} & RGB-D
& 18 & -- & 18 & 18 \\
NRGBD~\cite{azinovic2022neural} & Synthetic
& 9 & -- & 9 & 9 \\
DTU~\cite{jensen2014large} & Structured light
& 22 & -- & -- & -- \\
ETH3D~\cite{schops2017multi} & LiDAR
& 13 & -- & 13 & -- \\
Bonn~\cite{palazzolo2019refusion} & RGB-D
& -- & 26 & 26 & 26 \\
TUM RGB-D~\cite{sturm2012benchmark} & RGB-D
& -- & 9 & 47 & 47 \\
DyCheck~\cite{gao2022monocular} & LiDAR
& -- & 14 & 14 & -- \\
\midrule
\textbf{Total} & --
& \textbf{200} & \textbf{49} & \textbf{161} & \textbf{134} \\
\bottomrule
\end{tabular}%
}
\end{table}

We evaluate on nine datasets covering static and dynamic scenes, with task-specific sequence counts summarized in Table~\ref{tab:geometry_eval_datasets}. Following VGGT and VGGT-$\Omega$~\cite{wang2025vggt,wang2026vggtomega}, we use 10 RGB frames per sequence, with fixed frame selections shared across all models. Images are resized to a longer side of 512 or 518 pixels for models with patch sizes of $16\times16$ or $14\times14$, respectively.

For datasets also used in our 3D training, we evaluate on sequences disjoint from the training set, following prior work on ScanNet++~\cite{depthanything3} and CO3Dv2~\cite{fast3r,wang2025pi}. Our evaluation includes 50 held-out ScanNet++ scenes, but depth and geometry evaluation uses only the 34 scenes that do not require anonymization masks. For TUM RGB-D, we use nine dynamic-object sequences for dynamic camera evaluation and all 47 selected sequences for depth and geometry.

\paragraph{Baseline configurations.}
All baselines use released weights without further training. (1) MapAnything~\cite{keetha2026mapanything} uses RGB-only inference. (2) CUT3R~\cite{cut3r} processes each sequence once, resetting its recurrent state between sequences. (3) VGGT~\cite{wang2025vggt} uses VGGT-1B without bundle adjustment, reconstructing geometry from predicted depth and cameras. (4) $\pi^3$~\cite{wang2025pi} and (5) Flow3r~\cite{cong2026flow3r} use their released checkpoints with predicted poses and point maps, extracting depth as the $z$-coordinate of each point in the corresponding camera's local coordinate system. (6) DA3~\cite{depthanything3} uses DA3-Giant-1.1 with the default \texttt{saddle\_balanced} strategy enabled, which automatically selects a reference frame based on image features. (7) VGGT-$\Omega$~\cite{wang2026vggtomega} uses the reproduced checkpoint, reconstructing geometry from predicted depth and cameras. For additional comparisons with concurrent work, (8) D\'ej\`aView~\cite{burzio2026dejaview} uses the official DVLT checkpoint with 16 recurrent inference steps, while (9) $\pi^4$~\cite{wang2026pi4} uses its released checkpoint in RGB-only, geometry-only mode.

\paragraph{Metrics and protocol.}
Camera pose evaluation follows VGGT-$\Omega$~\cite{wang2026vggtomega}. We evaluate all 45 image pairs in each ten-frame sequence, using the maximum of the rotation and translation-direction angular errors, with opposite translation directions treated as equivalent. We report AUC@3 and AUC@30, which measure the area under the cumulative error distribution up to 3° and 30°, respectively, using one-degree bins. For depth, predictions undergo per-frame scale-and-shift alignment before computing AbsRel and $\delta_{1.25}$. The latter measures the percentage of valid pixels for which both the predicted-to-ground-truth depth ratio and its inverse are below 1.25. Valid ground-truth depths lie between 0.1 and 100\,m.

For geometry, we follow the alignment protocol of $\pi^3$~\cite{wang2025pi}, fitting a single similarity transformation per sequence and refining the alignment with rigid ICP. We report corresponding-point MSE normalized by the squared ground-truth scene radius, defined as the mean distance of valid ground-truth points from their centroid. We also report F@5\%, the harmonic mean of nearest-neighbor precision and recall computed using a distance threshold of 5\% of the scene radius.

\providecommand{\best}[1]{\cellcolor{rankfirst}#1}
\providecommand{\second}[1]{\cellcolor{ranksecond}#1}
\providecommand{\third}[1]{\cellcolor{rankthird}#1}
\providecommand{\ranklegend}{%
  \colorbox{rankfirst}{Best},
  \colorbox{ranksecond}{second-best}, and
  \colorbox{rankthird}{third-best}}

\subsection{Additional Quantitative Results}
\label{app:geometry_quantitative}

We report average rankings and per-dataset results for OpenVGL and
the baselines evaluated in the main paper under the same evaluation
protocol. In all tables, \#Seq.\ denotes the number of 3D-labeled
training sequences.

\subsubsection{Average Rankings Across Datasets}
\label{app:geometry_rankings}

Table~\ref{tab:geometry_average_ranks} reports average rankings across
datasets. Since large gains on individual datasets can dominate average
performance, we use average rankings to assess how consistently each
method performs across datasets. For each metric, we rank methods
within each dataset and average their ranks, giving equal weight to
each dataset. We compute ranks using scores rounded to six decimal
places. Tied methods share the best rank they occupy.

OpenVGL achieves the best average rank on more metrics than any other method, leading on both camera pose metrics in static scenes and on AbsRel for depth prediction. It also ranks among the top three methods across all metrics.

\begingroup
\providecolor{rankfirst}{RGB}{255,179,179}
\providecolor{ranksecond}{RGB}{255,204,153}
\providecolor{rankthird}{RGB}{255,255,153}
\def\best#1{\cellcolor{rankfirst}#1}
\def\second#1{\cellcolor{ranksecond}#1}
\def\third#1{\cellcolor{rankthird}#1}
\def\ranklegend{%
  \colorbox{rankfirst}{Best},
  \colorbox{ranksecond}{second-best}, and
  \colorbox{rankthird}{third-best}}

\subsubsection{Per-Dataset Results}
\label{app:geometry_per_dataset}

We provide per-dataset results for camera pose estimation in static
scenes (Table~\ref{tab:geometry_static_per_dataset}) and dynamic
scenes (Table~\ref{tab:geometry_dynamic_per_dataset}), depth prediction
(Table~\ref{tab:geometry_depth_per_dataset}), and 3D reconstruction
(Table~\ref{tab:geometry_reconstruction_per_dataset}).
Scores that tie at the displayed precision share the same color.

% ============================================================
% Average rankings
% ============================================================
\begin{table*}[t]
\caption{
\textbf{Average rankings across evaluation datasets.}
Lower average ranks are better in every column.
\ranklegend\ average ranks in each column are highlighted.
}
\label{tab:geometry_average_ranks}
\vspace{-0.2cm}
\centering
\footnotesize
\setlength{\tabcolsep}{3pt}
\renewcommand{\arraystretch}{1.12}
\begin{tabularx}{\textwidth}{lr*{8}{>{\centering\arraybackslash}X}}
\toprule
\textbf{Method}
& \textbf{3D labels}
& \multicolumn{2}{c}{\textbf{Static camera}}
& \multicolumn{2}{c}{\textbf{Dynamic camera}}
& \multicolumn{2}{c}{\textbf{Depth}}
& \multicolumn{2}{c}{\textbf{Geometry}} \\
\cmidrule(lr){2-2}
\cmidrule(lr){3-4}
\cmidrule(lr){5-6}
\cmidrule(lr){7-8}
\cmidrule(l){9-10}
& \#Seq.
& AUC@3 & AUC@30
& AUC@3 & AUC@30
& AbsRel & $\delta_{1.25}$
& MSE & F@5\% \\
\midrule
D\'ej\`aView & 167K
& 5.33 & 4.67 & \third{3.67} & 3.67
& 6.43 & 6.86 & 6.20 & 6.40 \\
MapAnything & 180K
& 8.67 & 8.83 & 9.33 & 9.33
& 7.00 & 5.57 & 7.00 & 6.60 \\
CUT3R & 240K
& 9.50 & 9.33 & 9.00 & 9.33
& 9.14 & 9.00 & 9.60 & 8.80 \\
VGGT & 400K
& 7.17 & 7.17 & 6.33 & 6.33
& 7.86 & 8.14 & 7.60 & 8.20 \\
$\pi^3$ & $\geq$500K
& 5.33 & 5.17 & 6.67 & 6.33
& \second{3.00} & \third{4.14}
& \third{3.40} & \third{3.40} \\
Flow3r & $\geq$520K
& 5.33 & 5.17 & 5.67 & 6.33
& 3.71 & \third{4.14}
& \best{2.60} & \best{2.20} \\
$\pi^4$ & $\geq$1M
& \third{3.83} & \third{4.17} & 6.33 & 5.67
& \third{3.57} & \best{2.57}
& 4.20 & 6.20 \\
DA3-Giant & 1.2M
& 4.00 & \third{4.17}
& \second{2.67} & \third{3.33}
& 5.43 & 5.29 & 5.20 & 4.60 \\
VGGT-$\Omega$ & 4M
& \second{3.00} & \second{3.50}
& \best{1.67} & \best{1.67}
& 6.43 & 6.29 & 6.00 & 6.20 \\
\midrule
\textbf{OpenVGL (Ours)} & \textbf{50K}
& \best{2.67} & \best{2.83}
& \third{3.67} & \second{2.67}
& \best{2.43} & \second{3.00}
& \second{3.20} & \second{2.40} \\
\bottomrule
\end{tabularx}
\vspace{-0.3cm}
\end{table*}

\begin{table*}[t]
\caption{
\textbf{Camera pose estimation on static scenes.}
We report AUC@3 and AUC@30 as percentages. Higher is better.
\ranklegend\ results in each column are highlighted.
}
\label{tab:geometry_static_per_dataset}
\vspace{-0.2cm}
\centering
\footnotesize
\setlength{\tabcolsep}{0.5pt}
\renewcommand{\arraystretch}{1.12}
\begin{tabularx}{\textwidth}{lr@{\hspace{5pt}}*{12}{>{\centering\arraybackslash}X}}
\toprule
\textbf{Method}
& \textbf{3D labels}
& \multicolumn{2}{c}{\textbf{ScanNet++}}
& \multicolumn{2}{c}{\textbf{CO3Dv2}}
& \multicolumn{2}{c}{\textbf{7Scenes}}
& \multicolumn{2}{c}{\textbf{NRGBD}}
& \multicolumn{2}{c}{\textbf{DTU}}
& \multicolumn{2}{c}{\textbf{ETH3D}} \\
\cmidrule(lr){2-2}
\cmidrule(lr){3-4}
\cmidrule(lr){5-6}
\cmidrule(lr){7-8}
\cmidrule(lr){9-10}
\cmidrule(lr){11-12}
\cmidrule(l){13-14}
& \#Seq.
& AUC@3 & AUC@30
& AUC@3 & AUC@30
& AUC@3 & AUC@30
& AUC@3 & AUC@30
& AUC@3 & AUC@30
& AUC@3 & AUC@30 \\
\midrule
D\'ej\`aView & 167K
& 28.19 & 85.54
& 30.84 & 80.99
& 21.98 & 83.10
& 81.32 & 96.00
& 87.81 & 98.78
& 45.13 & \third{87.36} \\
MapAnything & 180K
& 35.54 & 86.74
& 12.77 & 69.68
& 11.77 & 71.48
& 39.75 & 87.32
& 4.78 & 72.55
& 20.51 & 60.95 \\
CUT3R & 240K
& 11.97 & 66.61
& 16.24 & 76.07
& 11.28 & 66.81
& 34.90 & 88.49
& 8.89 & 76.25
& 8.43 & 48.85 \\
VGGT & 400K
& 5.63 & 59.63
& 21.44 & 77.06
& 18.40 & 76.96
& 70.53 & 91.90
& \best{98.38} & \best{99.84}
& 30.26 & 75.53 \\
$\pi^3$ & $\geq$500K
& \second{66.00} & \second{92.71}
& 50.95 & 86.99
& 19.18 & 81.96
& 74.65 & 95.60
& 67.10 & 96.58
& 36.70 & 79.08 \\
Flow3r & $\geq$520K
& \third{58.90} & \third{91.50}
& 49.33 & 86.90
& \second{22.88} & \best{85.26}
& 73.58 & 94.81
& 60.74 & 95.73
& 30.71 & 76.70 \\
$\pi^4$ & $\geq$1M
& 54.39 & 91.07
& \best{56.86} & \third{87.98}
& 21.98 & \third{83.40}
& 78.11 & 94.00
& 71.11 & 97.04
& \second{53.16} & \second{90.28} \\
DA3-Giant & 1.2M
& 19.32 & 72.32
& 44.15 & 87.26
& \third{22.06} & 82.07
& \best{88.89} & \best{97.43}
& \second{91.89} & \second{99.19}
& 50.60 & 80.02 \\
VGGT-$\Omega$ & 4M
& 32.00 & 82.03
& \second{56.62} & \best{88.42}
& 22.02 & 81.09
& \second{84.69} & \second{97.00}
& \third{90.57} & \third{99.04}
& \best{53.28} & \best{90.85} \\
\midrule
\textbf{OpenVGL (Ours)} & \textbf{50K}
& \best{77.33} & \best{94.77}
& \third{55.40} & \second{88.37}
& \best{25.06} & \second{83.83}
& \third{82.39} & \third{96.09}
& 75.22 & 97.46
& \third{52.76} & 81.66 \\
\bottomrule
\end{tabularx}
\vspace{-0.3cm}
\end{table*}

\begin{table*}[t]
\caption{
\textbf{Camera pose estimation on dynamic scenes.}
We report AUC@3 and AUC@30 as percentages. Higher is better.
For TUM RGB-D, we use the sequences with dynamic objects.
\ranklegend\ results in each column are highlighted.
}
\label{tab:geometry_dynamic_per_dataset}
\vspace{-0.2cm}
\centering
\footnotesize
\setlength{\tabcolsep}{3pt}
\renewcommand{\arraystretch}{1.12}
\begin{tabularx}{\textwidth}{lr*{6}{>{\centering\arraybackslash}X}}
\toprule
\textbf{Method}
& \textbf{3D labels}
& \multicolumn{2}{c}{\textbf{Bonn}}
& \multicolumn{2}{c}{\textbf{TUM RGB-D}}
& \multicolumn{2}{c}{\textbf{DyCheck}} \\
\cmidrule(lr){2-2}
\cmidrule(lr){3-4}
\cmidrule(lr){5-6}
\cmidrule(l){7-8}
& \#Seq.
& AUC@3 & AUC@30
& AUC@3 & AUC@30
& AUC@3 & AUC@30 \\
\midrule
D\'ej\`aView & 167K
& \best{17.86} & \best{70.79}
& \third{32.35} & \third{77.25}
& 12.96 & 77.26 \\
MapAnything & 180K
& 6.92 & 51.56
& 8.72 & 58.65
& 3.33 & 62.03 \\
CUT3R & 240K
& 5.50 & 48.83
& 10.12 & 59.93
& 6.14 & 63.53 \\
VGGT & 400K
& 14.56 & 66.35
& 29.71 & 74.76
& 12.75 & 70.48 \\
$\pi^3$ & $\geq$500K
& 9.86 & 61.45
& 24.69 & 73.47
& 22.59 & 81.46 \\
Flow3r & $\geq$520K
& 14.99 & 69.00
& 24.28 & 72.35
& 25.29 & 80.88 \\
$\pi^4$ & $\geq$1M
& 4.87 & 50.32
& 31.93 & 77.12
& 39.15 & 86.90 \\
DA3-Giant & 1.2M
& \third{16.04} & \third{70.56}
& 32.02 & 74.76
& \best{51.75} & \second{89.50} \\
VGGT-$\Omega$ & 4M
& \second{17.09} & \second{70.70}
& \best{38.60} & \second{78.40}
& \second{49.47} & \best{90.17} \\
\midrule
\textbf{OpenVGL (Ours)} & \textbf{50K}
& 13.68 & 69.68
& \second{35.06} & \best{78.89}
& \third{43.28} & \third{88.23} \\
\bottomrule
\end{tabularx}
\vspace{-0.3cm}
\end{table*}

\begin{table*}[t]
\caption{
\textbf{Depth prediction by dataset.}
We report AbsRel ($\downarrow$) and $\delta_{1.25}$ (\%, $\uparrow$)
after aligning scale and shift independently for each frame.
\ranklegend\ results in each column are highlighted.
}
\label{tab:geometry_depth_per_dataset}
\vspace{-0.2cm}
\centering
\footnotesize
\setlength{\tabcolsep}{1.5pt}
\renewcommand{\arraystretch}{1.12}
\begin{tabularx}{\textwidth}{lr@{\hspace{5pt}}*{14}{>{\centering\arraybackslash}X}}
\toprule
\textbf{Method}
& \textbf{3D labels}
& \multicolumn{2}{c}{\textbf{ScanNet++}}
& \multicolumn{2}{c}{\textbf{7Scenes}}
& \multicolumn{2}{c}{\textbf{NRGBD}}
& \multicolumn{2}{c}{\textbf{ETH3D}}
& \multicolumn{2}{c}{\textbf{Bonn}}
& \multicolumn{2}{c}{\textbf{TUM RGB-D}}
& \multicolumn{2}{c}{\textbf{DyCheck}} \\
\cmidrule(lr){2-2}
\cmidrule(lr){3-4}
\cmidrule(lr){5-6}
\cmidrule(lr){7-8}
\cmidrule(lr){9-10}
\cmidrule(lr){11-12}
\cmidrule(lr){13-14}
\cmidrule(l){15-16}
& \#Seq.
& AbsRel & $\delta_{1.25}$
& AbsRel & $\delta_{1.25}$
& AbsRel & $\delta_{1.25}$
& AbsRel & $\delta_{1.25}$
& AbsRel & $\delta_{1.25}$
& AbsRel & $\delta_{1.25}$
& AbsRel & $\delta_{1.25}$ \\
\midrule
D\'ej\`aView & 167K
& 0.0399 & 97.06
& \third{0.0420} & 95.67
& 0.0152 & 98.88
& 0.0199 & 99.58
& 0.0298 & 98.65
& 0.0427 & 97.24
& 0.0550 & 95.64 \\
MapAnything & 180K
& \second{0.0304} & \best{98.28}
& 0.0468 & 96.33
& 0.0197 & 99.13
& 0.0410 & 98.47
& 0.0297 & 98.77
& 0.0573 & 96.58
& 0.0557 & 96.28 \\
CUT3R & 240K
& 0.0480 & 96.16
& 0.0531 & 94.94
& 0.0306 & 97.89
& 0.0374 & 97.84
& 0.0326 & 98.25
& 0.0584 & 94.50
& 0.0705 & 93.18 \\
VGGT & 400K
& 0.0674 & 93.40
& 0.0525 & 94.51
& 0.0109 & \second{99.32}
& 0.0235 & 98.74
& 0.0332 & 98.10
& 0.0489 & 96.36
& 0.0683 & 92.71 \\
$\pi^3$ & $\geq$500K
& \third{0.0309} & 97.43
& \best{0.0351} & \best{96.86}
& \third{0.0108} & 99.23
& \third{0.0147} & \third{99.74}
& \third{0.0269} & 98.54
& \second{0.0313} & \second{98.10}
& 0.0454 & 96.64 \\
Flow3r & $\geq$520K
& 0.0318 & 97.44
& 0.0500 & 94.62
& \best{0.0088} & \best{99.45}
& 0.0161 & 99.67
& \best{0.0183} & \best{99.21}
& 0.0344 & 97.44
& 0.0412 & 97.61 \\
$\pi^4$ & $\geq$1M
& 0.0333 & \third{97.47}
& \second{0.0364} & \third{96.69}
& 0.0128 & 99.27
& \second{0.0140} & \best{99.83}
& 0.0286 & \third{98.80}
& \third{0.0322} & \third{98.00}
& \best{0.0355} & \best{97.82} \\
DA3-Giant & 1.2M
& 0.0466 & 96.80
& 0.0432 & 95.91
& \second{0.0099} & \third{99.31}
& 0.0169 & 99.71
& 0.0296 & 98.63
& 0.0453 & 97.31
& 0.0455 & 96.97 \\
VGGT-$\Omega$ & 4M
& 0.0372 & 97.16
& 0.0574 & 94.72
& 0.0120 & 99.23
& \best{0.0137} & \second{99.77}
& 0.0451 & 97.04
& 0.0589 & 96.01
& \third{0.0379} & \third{97.66} \\
\midrule
\textbf{OpenVGL (Ours)} & \textbf{50K}
& \best{0.0300} & \second{97.56}
& \second{0.0364} & \second{96.70}
& 0.0127 & 98.94
& \third{0.0147} & 99.71
& \second{0.0257} & \second{98.84}
& \best{0.0295} & \best{98.46}
& \second{0.0359} & \second{97.67} \\
\bottomrule
\end{tabularx}
\vspace{-0.3cm}
\end{table*}

% ============================================================
% 3D reconstruction
% ============================================================
\begin{table*}[t]
\caption{
\textbf{3D reconstruction by dataset.}
We report radius-normalized MSE and F@5\% (in percent)
after fitting a similarity transform to each sequence and
refining the alignment with rigid ICP.
\ranklegend\ results in each column are highlighted.
}
\label{tab:geometry_reconstruction_per_dataset}
\vspace{-0.2cm}
\centering
\footnotesize
\setlength{\tabcolsep}{3pt}
\renewcommand{\arraystretch}{1.12}
\begin{tabularx}{\textwidth}{lr*{10}{>{\centering\arraybackslash}X}}
\toprule
\textbf{Method}
& \textbf{3D labels}
& \multicolumn{2}{c}{\textbf{ScanNet++}}
& \multicolumn{2}{c}{\textbf{7Scenes}}
& \multicolumn{2}{c}{\textbf{NRGBD}}
& \multicolumn{2}{c}{\textbf{Bonn}}
& \multicolumn{2}{c}{\textbf{TUM RGB-D}} \\
\cmidrule(lr){2-2}
\cmidrule(lr){3-4}
\cmidrule(lr){5-6}
\cmidrule(lr){7-8}
\cmidrule(lr){9-10}
\cmidrule(l){11-12}
& \#Seq.
& MSE $\downarrow$ & F@5\% $\uparrow$
& MSE $\downarrow$ & F@5\% $\uparrow$
& MSE $\downarrow$ & F@5\% $\uparrow$
& MSE $\downarrow$ & F@5\% $\uparrow$
& MSE $\downarrow$ & F@5\% $\uparrow$ \\
\midrule
D\'ej\`aView & 167K
& 0.0505 & 91.07
& 0.0570 & 92.75
& 0.0138 & 95.83
& 0.0191 & 90.08
& 0.1111 & 85.03 \\
MapAnything & 180K
& \third{0.0451} & \third{93.87}
& 0.0983 & 85.20
& 0.0216 & 92.04
& 0.0184 & \third{92.27}
& 0.1668 & 77.51 \\
CUT3R & 240K
& 0.0966 & 77.86
& 0.1247 & 80.71
& 0.0486 & 85.44
& 0.0207 & 91.71
& 0.2148 & 74.16 \\
VGGT & 400K
& 0.0903 & 69.43
& 0.0796 & 87.81
& 0.0105 & 96.54
& 0.0241 & 88.54
& 0.1197 & 81.91 \\
$\pi^3$ & $\geq$500K
& \second{0.0425} & 93.26
& \second{0.0441} & \best{94.89}
& \third{0.0100} & 97.49
& 0.0201 & 91.63
& \third{0.0646} & \second{89.19} \\
Flow3r & $\geq$520K
& \best{0.0369} & \best{93.92}
& 0.0641 & 92.99
& \best{0.0085} & \second{98.03}
& \best{0.0117} & \best{95.74}
& 0.0753 & \third{88.42} \\
$\pi^4$ & $\geq$1M
& 0.0557 & 93.24
& \third{0.0446} & \third{93.94}
& 0.0134 & 95.23
& \third{0.0175} & 88.48
& \second{0.0470} & 86.06 \\
DA3-Giant & 1.2M
& 0.0561 & 80.99
& 0.0492 & 90.15
& 0.0115 & \best{98.04}
& 0.0176 & 92.03
& 0.0894 & 87.01 \\
VGGT-$\Omega$ & 4M
& 0.0488 & 89.02
& 0.0769 & 89.74
& \second{0.0087} & \third{97.60}
& 0.0334 & 89.67
& 0.1059 & 85.56 \\
\midrule
\textbf{OpenVGL (Ours)} & \textbf{50K}
& 0.0454 & \second{93.91}
& \best{0.0438} & \second{94.15}
& 0.0149 & 96.64
& \second{0.0151} & \second{94.56}
& \best{0.0462} & \best{90.32} \\
\bottomrule
\end{tabularx}
\vspace{-0.3cm}
\end{table*}

\endgroup

\subsection{Additional Qualitative Results}
\label{app:geometry_qualitative}

We provide additional qualitative results to illustrate the reconstruction quality of our model across diverse scenes and challenging real-world conditions.

\subsubsection{In-the-Wild Reconstructions}
\label{app:geometry_in_the_wild}

\begin{figure*}[t]
  \centering
  \includegraphics[width=\linewidth]{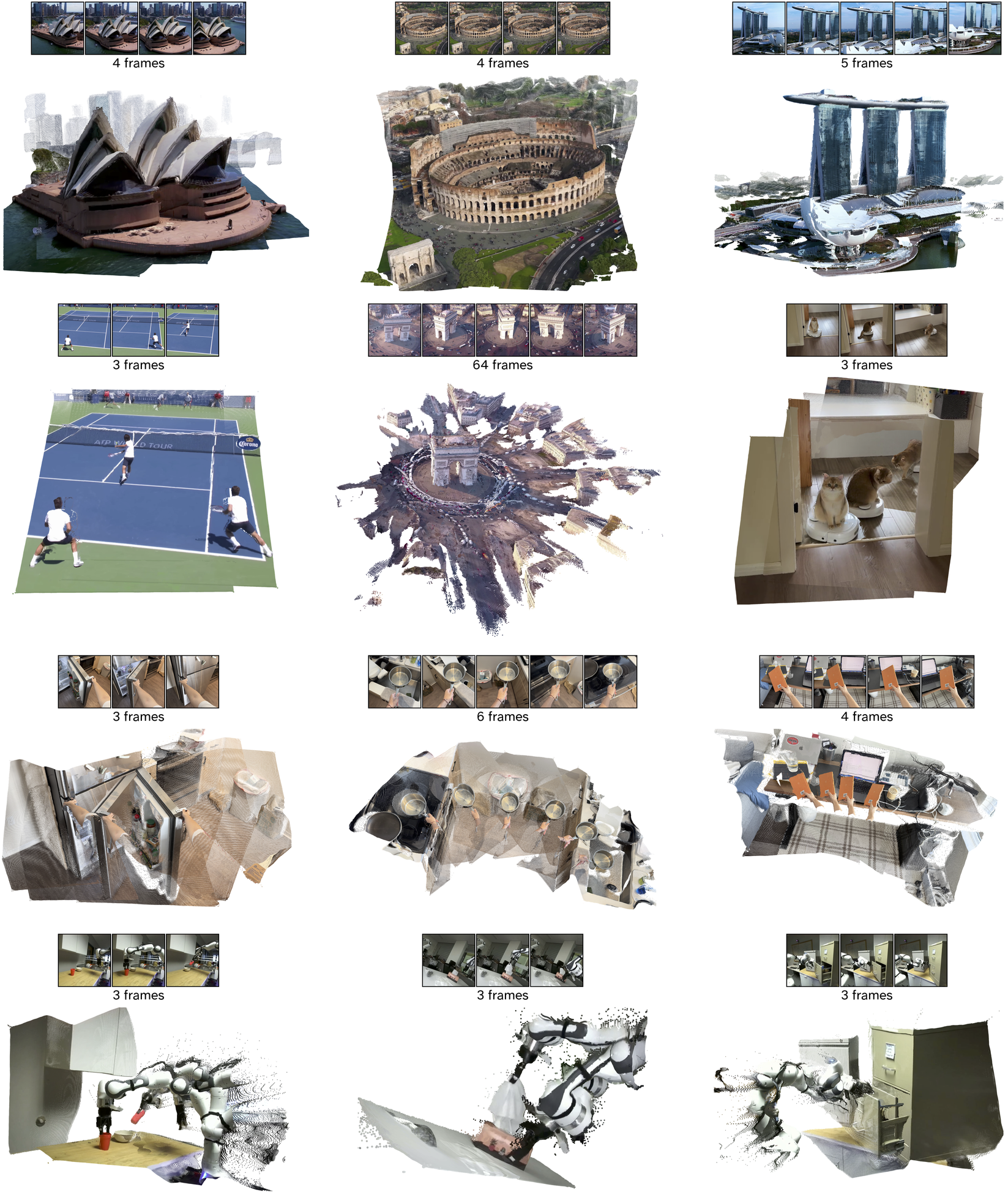}

    \caption{
    \textbf{Additional in-the-wild 3D reconstruction visualizations.}
    Reconstructions of additional in-the-wild sequences across static, dynamic, egocentric, and robotic scenes. Our model produces coherent geometry across a wide range of input frame counts and scene scenarios.
    }
    
  \label{fig:visual_add}
\end{figure*}

To further demonstrate the robustness and generalization of our model, we present additional in-the-wild 3D reconstructions across static, dynamic, egocentric, and robotic scenes, as shown in Fig.~\ref{fig:visual_add}.

\subsubsection{Comparisons with Baselines}
\label{app:geometry_qualitative_comparisons}

\begin{figure*}[t]
  \centering
  \includegraphics[width=\linewidth]{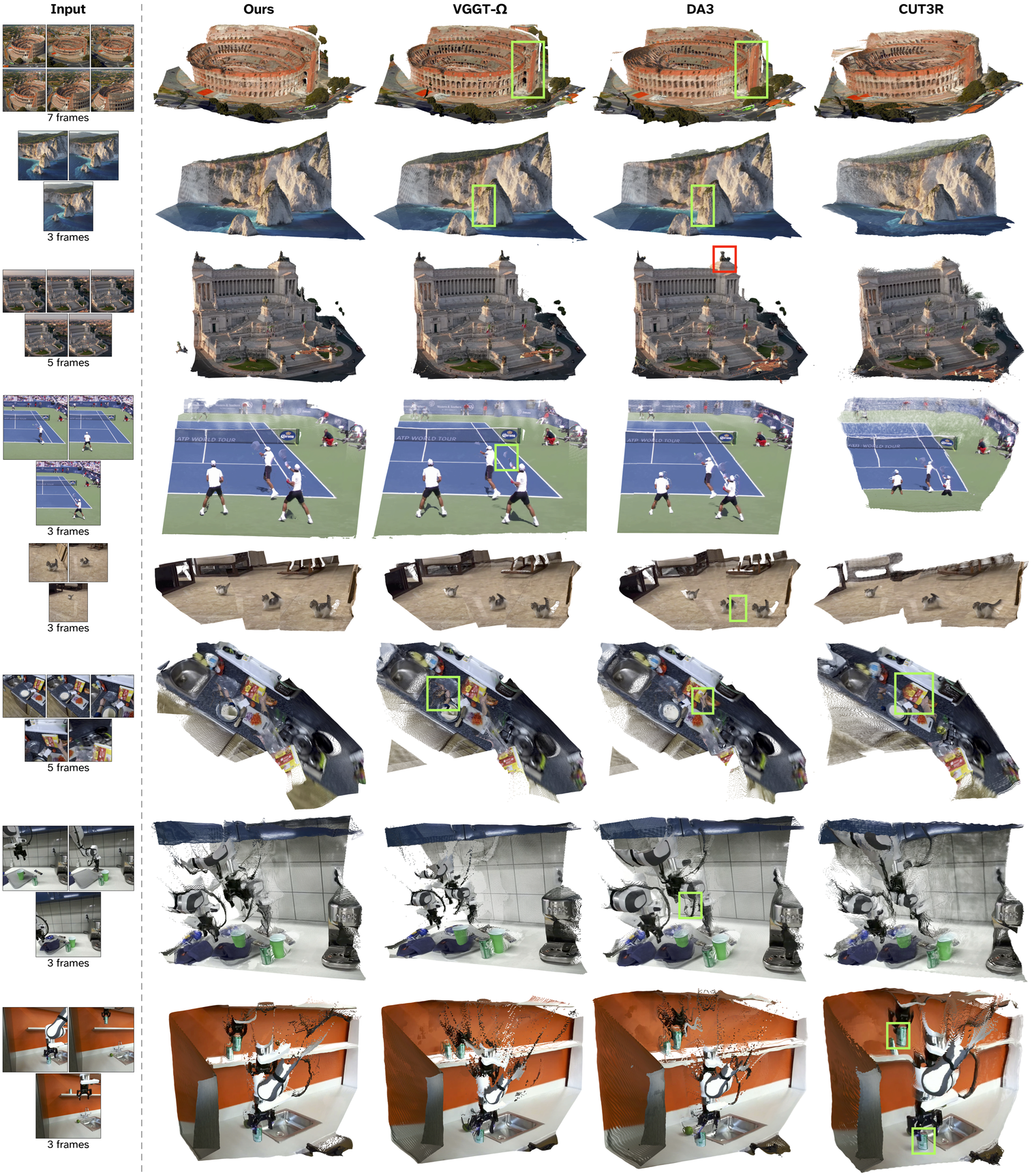}

    \caption{
    \textbf{Additional qualitative comparisons with baselines.}
    We compare 3D reconstructions from our model and competing methods on challenging in-the-wild sequences. Our model matches or surpasses the baselines in reconstruction quality, producing coherent geometry across diverse scenes.
    }
    \label{fig:visual_comparison_1}
\end{figure*}

We present additional qualitative comparisons with leading baselines on challenging in-the-wild sequences in Fig.~\ref{fig:visual_comparison_1}. Our model produces 3D reconstructions that match or surpass competing methods across diverse scenes, demonstrating robust generalization despite using substantially fewer 3D-labeled training sequences.

